\PassOptionsToPackage{main,final}{neurips_2026}
\documentclass{article}

\usepackage[nonatbib]{neurips_2026}

\usepackage[utf8]{inputenc} 
\usepackage[T1]{fontenc}    
\usepackage{url}            
\usepackage{booktabs}       
\usepackage{amsfonts}       
\usepackage{nicefrac}       
\usepackage{microtype}      
\usepackage{xcolor}         
\usepackage{graphicx}
\usepackage{algorithm}

\usepackage{amsmath}
\usepackage{amssymb}
\usepackage{mathtools}
\usepackage{amsthm}
\usepackage{wrapfig}
\usepackage{listings}
\usepackage{colortbl}
\usepackage{tabulary}
\usepackage{etoolbox}
\usepackage{multirow}
\usepackage{enumitem}
\usepackage{xspace}
\usepackage{placeins}      
\usepackage{needspace}      
\usepackage{hyperref}       
\usepackage{xurl}           

\usepackage[
    style=numeric,
    maxbibnames=15,
    maxcitenames=3,
    natbib=true,
    maxalphanames=10,
    backend=biber,
    sorting=nty,
    backref=true
]{biblatex}

\newcolumntype{x}[1]{>{\centering\arraybackslash}p{#1pt}}
\newcolumntype{y}[1]{>{\raggedright\arraybackslash}p{#1pt}}
\newcolumntype{z}[1]{>{\raggedleft\arraybackslash}p{#1pt}}

\renewcommand{\paragraph}[1]{\vspace{.05em}\noindent\textbf{#1}}

\makeatletter
\def\onedot{.}

\def\eg{\emph{e.g}\onedot} 
\def\ie{\emph{i.e}\onedot}

\makeatother

\definecolor{codeblue}{rgb}{0.25,0.5,0.5}
\definecolor{codekw}{rgb}{0.85, 0.18, 0.50}
\definecolor{codesign}{RGB}{0, 0, 255}
\definecolor{codefunc}{rgb}{0.85, 0.18, 0.50}

\lstdefinelanguage{PythonFuncColor}{
  language=Python,
  keywordstyle=\color{blue}\bfseries,
  commentstyle=\color{codeblue},
  stringstyle=\color{orange},
  showstringspaces=false,
  basicstyle=\ttfamily\small,
  literate=
    {model}{{\color{codefunc}model}}{1}
    {compute_V}{{\color{codefunc}compute\_V}}{1}
    {randn}{{\color{codefunc}randn}}{1}
    {stopgrad}{{\color{codefunc}stopgrad}}{1}
    {mean}{{\color{codefunc}mean}}{1}
    {cat}{{\color{codefunc}cat}}{1}
    {eye}{{\color{codefunc}eye}}{1}
    {affinity}{{\color{codefunc}affinity}}{1}
    {softmax}{{\color{codefunc}softmax}}{1}
    {mse_loss}{{\color{codefunc}mse\_loss}}{1}
    {sqrt}{{\color{codefunc}sqrt}}{1}
    {split}{{\color{codefunc}split}}{1}
    {sum}{{\color{codefunc}sum}}{1}
    {concat}{{concat} }{1}
}

\newcommand{\methodname}{Self-Cleaning Diffusion\xspace}

\theoremstyle{plain}
\newtheorem{theorem}{Theorem}[section]

\newtheorem{lemma}[theorem]{Lemma}
\newtheorem{corollary}[theorem]{Corollary}
\theoremstyle{definition}

\theoremstyle{remark}
\newtheorem{remark}[theorem]{Remark}

\newif\ifreview
\reviewfalse
\definecolor{addcolor}{RGB}{0,84,201}
\definecolor{delcolor}{RGB}{205,32,32}
\definecolor{provcolor}{RGB}{122,48,160}
\DeclareRobustCommand{\ADD}[1]{\ifreview{\color{addcolor}#1}\else#1\fi}

\newcommand{\ADDBEGIN}{\ifreview\begingroup\color{addcolor}\fi}
\newcommand{\ADDEND}{\ifreview\endgroup\fi}
\newcommand{\ADDON}{\ifreview\color{addcolor}\fi}
\DeclareRobustCommand{\PROV}[1]{\ifreview{\leavevmode\color{provcolor}\sffamily\scriptsize[\,#1\,]}\fi}

\title{\methodname Models}
\author{%
  Adrian Rodriguez-Munoz$^{1}$\thanks{Correspondence to: \texttt{adrianrm@mit.edu}.} \quad Adam Klivans$^{2}$ \quad Antonio Torralba$^{1}$ \\
  \textbf{Constantinos Daskalakis$^{1}$ \quad Giannis Daras$^{1}$} \\[0.5em]
  $^{1}$MIT, Department of Electrical Engineering and Computer Science \\
  $^{2}$UT Austin, Department of Computer Science
}

\addtocontents{toc}{\protect\setcounter{tocdepth}{0}}

\begin{document}

\maketitle

\begin{abstract}
We present \methodname, a principled and effective framework for training diffusion models from heterogeneous data. In many domains, high-quality data is scarce or expensive to collect, while low-quality and out-of-distribution (OOD) data is abundant. Leveraging these ubiquitous samples is critical for scaling generative models. Still, principled techniques remain elusive, leaving practitioners to rely on simple heuristics such as high-quality finetuning or explicit quality conditioning. \methodname bridges this gap by decoupling data correction from prior learning. We first train a transport map between the abundant OOD and the limited in-distribution samples. We then train an unconditional generative prior on a mixture of the few in-distribution samples and \textit{noisy} versions of the transported points. Crucially, this noise injection prevents learning errors in the transport map from propagating to the generative prior. Theoretically, we demonstrate that transporting OOD samples towards the empirical proxy reduces the distance to the underlying distribution under mild assumptions. Empirically, we achieve state-of-the-art results across a diverse range of settings, from mitigating synthetic corruptions to increasing diversity and transcending dataset quality.
\end{abstract}

\begin{figure}[!htp]
    \centering
    \vspace{-1em}
    \includegraphics[width=\linewidth, trim=0 11.5pt 0 8pt, clip]{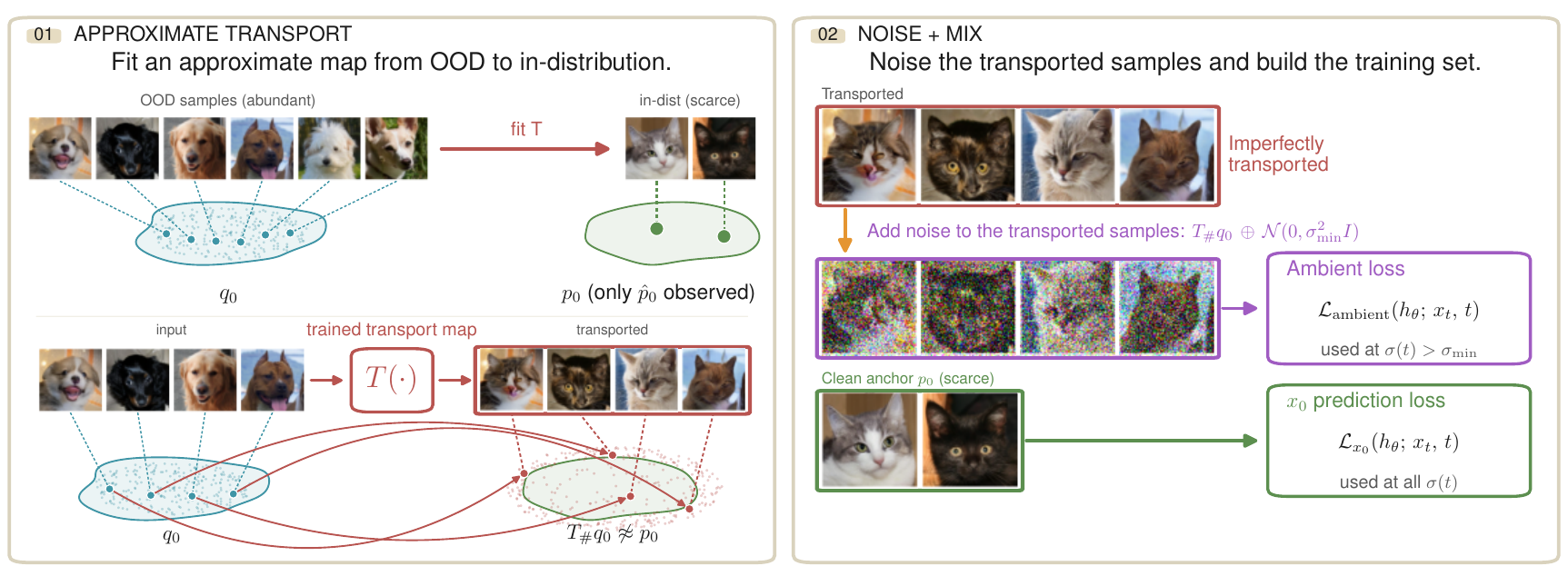}
    \vspace{-1em}
    \caption{Visual illustration of our algorithm. \small{In stage 1, we fit a transport map $T$ between 
    a large set of OOD samples (blue points) and a small set of in-distribution samples (green points). The transported points often land outside of the target manifold since the map is only trained with limited clean targets. In Stage 2, we add noise to the transported samples to ``erase'' mistakes made by the transport map. The combined set of the limited clean samples and the \textit{noisy} transformed samples becomes the training dataset for our diffusion model. The transported datapoints only contribute in the high-noise regime of the diffusion process.}}
    \vspace{-1em}
    \label{fig:method_fig}
\end{figure}

\section{Introduction}
The impressive success of the Generative AI field over the last couple of years is attributed vastly to scale; of compute, parameters and data~\citep{kaplan2020scaling, henighan2020scaling, chinchilla}. From these three axes of scaling, data is becoming perhaps the most critical resource~\citep{running_out_of_data}. Indeed, in many applications, especially in science, collecting large-scale high-quality datasets is challenging, posing significant roadblocks to the wider adoption of Generative AI in such fields~\citep{wang2023scientific, ambient_proteins}. While collecting high-quality data is expensive (or sometimes impossible), low-quality or out-of-distribution data is cheaper and widely available. 

Recently, there has been an explosive growth of interest in developing principled methods to leverage imperfect data during training effectively~\citep{omni, ambient_proteins, ambient_diffusion, shah2025does, dataloops, hosseintabar2025diffem, sfbd, sfbdomni, rozet2024learning, park2025measurement, bai2024expectation, modi2025generative, kawar2023gsure, aali2023solving, matsuzaki2026score, bora2018ambientgan}. Despite the increased interest in this topic, the proposed methods are not widely adopted in training pipelines for generative modeling. Instead, commercial models often rely on simple heuristics to deal with the heterogeneity of the training samples, including aggressive filtering methods~\citep{gadre2023datacomp, li2024datacomplm, laion400m}, high-quality finetuning~\citep{dai2023emu, podell2023sdxl, sd3}, explicitly conditioning the model on sample quality~\citep{podell2023sdxl, chen2023pixart, zheng2024any}, loss or gradient reweighting~\citep{padmakumar2024does}, and data-mixing~\citep{gadre2023datacomp, sd3}. A potential reason for this lack of broader adoption is that often the developed algorithms suffer from (at least) one of the following issues: (a) they assume knowledge of the degradation process~\citep{bai2024expectation, hosseintabar2025diffem, ambient_diffusion}, (b) they are too wasteful~\cite{omni, ambient_proteins} (essentially reverting to filtering of the out-of-distribution data), (c) they add significant computational overhead to the training process~\citep{dataloops, hosseintabar2025diffem, bai2024expectation, consistent_diffusion_meets_tweedie, consistent_diffusion}.

To bridge the gap between principled theory and scalable practice, we propose \methodname: a computationally efficient framework for training diffusion models using a small anchor of in-distribution data and a massive corpus of imperfect, synthetic, or domain-shifted data. \methodname operates on a simple but powerful premise: we decouple data-cleaning from the training of the generative prior. Our framework consists of two straightforward stages. First, we train a transport map to project the abundant OOD data into the in-distribution space. Second, we train an unconditional diffusion model on a mixture of the initial in-distribution samples and \textit{noisy} versions of the transported samples. Crucially, injecting noise accounts for learning errors in the transport map, preventing error propagation across stages~\cite{alemohammad2024self, alemohammad2024selfimproving}. This decoupled approach yields distinct theoretical advantages. Learning solely from a limited in-distribution dataset incurs high statistical error, while directly mixing in OOD samples induces severe sampling bias. Our methodology improves upon this trade-off: it reduces statistical error by effectively expanding the sample size, while actively shrinking bias by transporting the OOD samples prior to generative modeling.

To demonstrate the efficacy of \methodname, we comprehensively validate our framework across a diverse spectrum of experimental scenarios. Our evaluations span from mitigating synthetic data corruptions, such as fog and blur applied to ImageNet, to utilizing data with severe out-of-distribution shifts. Furthermore, we show that our framework can transcend the image quality of datasets without relying on any additional pristine data. Across all these settings, our approach consistently outperforms prior state-of-the-art techniques for learning from heterogeneous data.

\section{Background and Related Work}

\subsection{Diffusion Modeling}
Diffusion is a prevailing framework for learning to sample from continuous, high-dimensional distributions~\citep{ncsn, ddpm}. The core idea is to reduce the problem of sampling from a distribution to an estimation problem that can be solved with supervised learning. In particular, in diffusion modeling, we are given access to samples $X_0 \sim p_0$ from the target distribution $p_0$ and we form noisy iterates $X_t = X_0 + \sigma(t) Z, \quad Z \sim \mathcal N(0, I_d)$, for different times $t$ sampled uniformly in $[0, T]$, where $T$ is a large constant and $\sigma(t)$ is an increasing function that determines the standard deviation of the noise at each time $t$. The goal then is to learn a function $h_{\theta}$, parametrized by $\theta \in \Theta$, that optimally denoises the noisy samples, using the following objective\footnote{There are several parametrizations of this objective, that often lead to superior results and faster sampling~\citep{liu2022flow, salimans2022progressive, karras2022elucidatingdesignspacediffusionbased}.}:

\begin{equation}
 J_{x_0}(\theta) = \mathbb E_{(X_0, t, X_t)}[\left|\left| h_{\theta}(X_t, t) - X_0 \right|\right|^2 ].   
 \label{eq:x0_objective}
\end{equation}

For any noise level $t$, the learned function $h_{\theta}(\cdot, t)$ is trained to approximate the conditional expectation $\mathbb E[X_0 | X_t=\cdot, t$], which is the optimal denoiser in the $l_2$-sense. A beautiful result from stochastic calculus guarantees that having access to the family of conditional expectations $\{ \mathbb E[X_0 | X_t=\cdot, t]\}_{t=0}^{\infty}$ suffices in order to sample from $p_0$ through a stochastic differential equation~\citep{oksendal2013stochastic, chen2022sampling, sde_diffusion}. A deterministic sampling process with similar sampling guarantees was established in~\citep{sde_diffusion}.

\subsection{Learning Diffusion Models from Corrupted Data}
\label{sec:background:corrupted_data}
In the discussion so far, we have assumed access to infinite number of samples from the target density $p_0$. However, in practice, we are typically dealing with a finite dataset of samples, $\mathcal D_{p_0} = \{X_0^{(i)}\}_{i=1}^{n}$. If the number of samples from the target distribution $p_0$ is small, then optimizing over this finite dataset leads to a poor estimation of the underlying continuous density~\citep{shah2025does, kadkhodaie2024generalization}. Hence, a plethora of recent works~\citep{omni, ambient_proteins, ambient_diffusion, shah2025does, dataloops, hosseintabar2025diffem, sfbd, sfbdomni, rozet2024learning, park2025measurement, bai2024expectation, modi2025generative, kawar2023gsure, aali2023solving, matsuzaki2026score} attempt to leverage additional samples $\mathcal D_{q_0} = \{Y_0^{(i)}\}_{i=1}^{m}$, that are distributed according to some other distribution $q_0$\footnote{Samples from $q_0$ can correspond to low-quality, synthetic or just simply out-of-distribution datapoints. For the rest of the paper, we refer to these samples as \textit{imperfect} or OOD datapoints, and we will be using these notations interchangeably.}.

The majority of the proposed methods assume that the relationship between the two distributions, $p_0$ and $q_0$, is known and simple. For example, in Ambient Diffusion~\citep{ambient_diffusion}, the authors show how to train diffusion models from linearly corrupted data, in Consistent Diffusion Meets Tweedie~\citep{consistent_diffusion_meets_tweedie} from samples with additive Gaussian noise, and there are Expectation-Maximization based approaches that can deal with any known and differentiable degradation channel~\citep{hosseintabar2025diffem, bai2024expectation, rozet2024learning}.

However, in most practical settings, the corruption process is not given, and $q_0$ can just represent some unknown distribution shift that appears naturally. To make this argument concrete, we can think of $p_0$ as the distribution of natural images captured by professional photographers and $q_0$ as the distribution of natural images captured by ordinary people. While there is definitely semantic overlap and an opportunity for learning from $q_0$ samples, a mathematical relationship between these two distributions is not known.

\subsubsection{Ambient Diffusion Omni}
A general approach to tackle this problem was proposed in Ambient Diffusion Omni~\citep{omni}. The key idea is that the addition of noise contracts distributional shifts, so for high-enough noise samples from $q_t = q_0 \circledast \mathcal N(0, \sigma^2(t) I_d)$ approximate well samples from $p_t = p_0 \circledast \mathcal N(0, \sigma^2(t) I_d)$. 
We denote with $\sigma(t_{\mathrm{min}})$ the smallest noise level for which $q_{t_{\mathrm{min}}}\approx p_{t_{\mathrm{min}}}$. For all $t: \sigma(t) > \sigma(t_{\mathrm{min}})$, the authors of~\citep{omni} 
can use corrupted data $Y_0 \sim q_0$ to approximate $\mathbb E[X_0 | X_t = \cdot, t]$ using the following objective:
\begin{gather}
    J_{\mathrm{ambient}}(\theta, Y_{t_{\mathrm{min}}}, t_{\mathrm{min}}, t ) = \mathbb E_{Y_t|Y_{t_{\mathrm{min}}}} \nonumber \\
    \bigg[\bigg|\bigg| \alpha(t, t_{\mathrm{min}})h_{\theta}(Y_t, t) + (1 - \alpha(t, t_{\mathrm{min}}))Y_t - Y_{t_{\mathrm{min}}}\bigg|\bigg|^2\bigg],
    \label{eq:ambient}
\end{gather}
where $\alpha(t, t_{\mathrm{min}}) = \frac{\sigma^2(t) - \sigma^2(t_{\mathrm{min}})}{\sigma^2(t)}$. This objective can only be used safely in the high-noise regime of the diffusion, i.e. for $t: \sigma(t) > \sigma(t_{\mathrm{min}})$, and hence, the utility of this approach depends on how large $\sigma(t_{\mathrm{min}})$ is. Our core insight in this work is that this approach can be very wasteful, especially for low-frequency corruptions. Take a mean-shift, for example. Even though the corruption process is very simple, the amount of (zero-mean) noise that needs to be added to erase it is infinity, rendering samples from $q_0$ useless for learning. The authors of~\citep{omni} primarily test their approach against high-frequency corruptions. Due to the spectral power-law of natural images, addition of noise effectively masks the high frequencies of a signal~\citep{torralba2024foundations, field1987relations, daras2023soft, dieleman2024spectral}. As a result, signals that are corrupted only in the high-frequency part of the spectrum can be safely used in large parts of the diffusion process without introducing biases. As we show in this work, the method of~\citep{omni} fails dramatically in low-frequency corruptions and other type of shifts that cannot be easily erased by additive Gaussian noise.

\PROV{Submission Sec. 2.2.2 condensed for the page budget; the full submission text is in App. B.4}\ADDBEGIN \subsubsection{Natural baselines}
Despite the lack of theoretical guarantees, practitioners rely on simple heuristics to leverage imperfect samples: high-quality fine-tuning~\citep{dai2023emu, podell2023sdxl, sd3}, data-mixing~\citep{gadre2023datacomp, sd3, li2024datacomplm}, and conditioning the model on sample quality~\citep{podell2023sdxl, chen2023pixart, zheng2024any}. We describe them in Appendix~\ref{sec:appendix:natural-baselines} and compare against them in Section~\ref{sec:experiments}. Inference-time and RL-based methods for steering the distribution~\citep{ho2022classifierfreediffusionguidance, classifier_guidance, alemohammad2024selfimproving, black2023training, zhang2024large} are complementary and can be combined with our findings.\ADDEND

\PROV{Submission text that was here moved to the appendix (page budget)}

\PROV{Submission text that was here moved to the appendix (page budget)}

\PROV{Submission text that was here moved to the appendix (page budget)}

\section{Method and Theoretical Results}
In this section, we explain the \methodname framework in detail. A high-level introduction of the algorithm is given in Section \ref{sec:algorithm}.
We provide a theoretical analysis in Section \ref{sec:theory} and we concretize implementation details in Section \ref{sec:practical_details}. 

To introduce some notation, we will be denoting by $\hat p_0$ the empirical distribution over in-distribution samples from $p_0$. Namely, $\hat p_0 := \tfrac{1}{n}\sum_{i=1}^n \delta_{X_i}$ where $X_1,\ldots, X_n \overset{\text{i.i.d.}}{\sim} p_0$.
For ease of presentation, we assume that we have sample access to $q_0$, i.e.~as many OOD samples as we want. We further assume that $p_0$ and $q_0$ are measures in $\mathbb R^d$ that have second moments, i.e.~belong to ${\cal P}_2(\mathbb R^d)$. We will also assume that $q_0$ is absolutely continuous, and that $W_2(q_0,p_0)>0$, where $W_2$ denotes the Wasserstein-2 distance between measures.

\subsection{\methodname}
\label{sec:algorithm}

A visual illustration of our approach is given in Figure \ref{fig:method_fig}. It consists of the following conceptual steps:
\begin{itemize}
    \item \textbf{Stage 1: Approximate Transport}. In this step, we fit a transport map $T(\cdot)$ between $q_0$ and $\hat p_0$. We think of this transport map as a conditional generative model that takes as input a sample from $q_0$ and tries to transform it into a sample of $p_0$. Unfortunately, we don't have access to $p_0$ directly, so we fit this transport map to its proxy, $\hat p_0$. To avoid the pathological trivial case of fully mapping to $\hat p_0$, which we already have, we penalize huge movements from $q_0$ during the fitting of the transport map. The hope is that even though we are not transporting to the actual distribution $p_0$, we are making some progress towards $p_0$ as we move towards its empirical proxy, $\hat p_0$. We formalize this intuition in the Theory Section and empirical ways of performing this mapping via Drifting Models~\citep{deng_generative_2026} in Section \ref{sec:practical_details}.
    \item \textbf{Stage 2: Accounting for errors in the transport map}. After the transport map is fit, we can get samples from the transported distribution $T\# q_0$. It is reasonable to expect that even though $T \# q_0$ is probably closer to $p_0$ than $q_0$ is, there is still a bias due to the limited size of samples we used to train the transport map. To reduce the bias, we use the Ambient Diffusion Omni~\citep{omni} trick: we noise the samples from $T\# q_0$ with the minimum noise level $t_{\mathrm{min}}$ needed such that: $T\# q_0 \circledast \mathcal N(0, \sigma^2(t_{\mathrm{min}})I) \approx p_0 \circledast \mathcal N(0, \sigma^2(t_{\mathrm{min}})I)$. Simply put, our approach noises the transported samples instead of the original OOD samples, with the hope that the noise level required to make them indistinguishable from real noisy samples is lower. Once again, we formalize this intuition in Section \ref{sec:theory}.

    \item \textbf{Stage 3: Training with noisy data}. Once the previous stage is complete, we have a dataset that is a mixture of a few clean datapoints ($\hat p_0$ distribution) and a large set of samples (transported points under noise) that approximate well $p_{t_{\mathrm{min}}}$. We use the clean samples to train the model for all diffusion levels using the objective of Eq. \ref{eq:x0_objective} and the noisy samples for all noise levels $t: \sigma(t) \geq \sigma(t_{\mathrm{min}})$ using the Ambient objective (Eq. \ref{eq:ambient}). \PROV{Stage 3 sentence: rebuttal, reply to pftM, `Sweeping for the Optimal Noise Level' (one more fine-tuning of model-All at the chosen sigma\_min), reworded}\ADD{This objective can also be applied in a short fine-tuning stage of a model pretrained on all the data (Section~\ref{sec:practical_details}).}
\end{itemize}
\ifreview\par{\color{delcolor}\footnotesize\textsf{[Submission version:]}       \textbf{Stage 3: Training with noisy data}. Once the previous stage is complete, we have a dataset that is a mixture of a few clean datapoints ($\hat p_0$ distribution) and a large set of samples (transported points under noise) that approximate well $p_{t_{\mathrm{min}}}$. We use the clean samples to train the model for all diffusion levels using the objective of Eq. \ref{eq:x0_objective} and the noisy samples for all noise levels $t: \sigma(t) \geq \sigma(t_{\mathrm{min}})$ using the Ambient objective (Eq. \ref{eq:ambient}).
 }\par\fi

\subsection{Theoretical Analysis}
\label{sec:theory}

We start our theoretical analysis by defining a regularized optimal transport problem from distribution $q_0$ to distribution $\hat p_0$, for any $s \in [0, 1]$, as follows:

\begin{gather}
\rho^\star_s \;=\; \arg\min_{\rho}\; \left\{ s W_2^2\big(\rho,\,\hat p_0 \big) \;+\; (1-s)\,W_2^2\big(\rho,\,q_0\big)\right\} .
\label{eq:simple-reg-ot}
\end{gather}

The first term pulls $\rho$ towards the empirical distribution, while taking $s <1$ prevents the optimizer to be trivial, i.e.~$\rho = \hat p_0$. The minimizer $\rho^\star_s$ exists for all $s \in [0,1]$, because $q_0$ and $\hat p_0$ have finite second moments~\cite{brenier1991polar}. It is also unique because $q_0$ is absolutely continuous. For the same reason, there exists a ($q_0$-almost everywhere) unique Brenier map $T:\mathbb{R}^d \rightarrow \mathbb{R}^d$ such that for all $s\in[0,1]$:
$$\rho^\star_s = ((1-s)\;{\rm Id} + s\;T)_{\#}q_0.$$

 In what follows, we treat $s$ as a parameter that we control. It is straightforward to see that if we allow ourselves to control $s$, we can always achieve at least the same distance to $p_0$ as the best of the endpoints, $q_0$ or $\hat p_0$. Indeed, for $s=1$ we recover $\hat p_0$, while for $s=0$ we recover $q_0$. The question is under which conditions can we strictly improve over both endpoints.

\begin{wrapfigure}{r}{0.3\textwidth}
    \centering
    \includegraphics[width=\linewidth, trim={24.7bp 40.3bp 25.9bp 26.6bp}, clip]{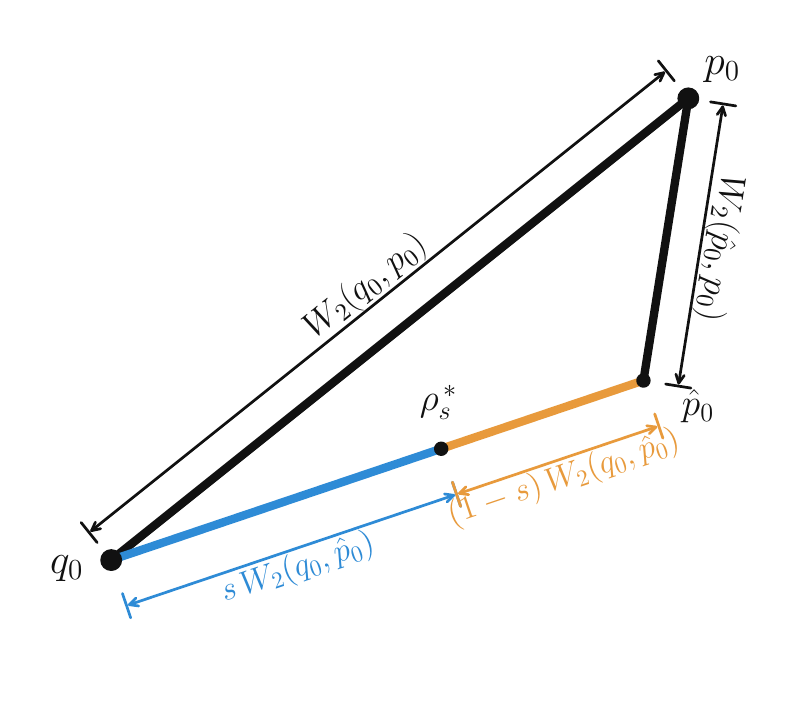}
    \caption{Geometric picture of geodesic paths between the empirical $\hat p_0$, the OOD $q_0$ and the target density $p_0$.}
    \label{fig:theory_geometry}
\end{wrapfigure}

We are now ready to present a tool that will help us identify conditions under which moving from $q_0$ part-way towards the empirical $\hat p_0$ produces a distribution closer to $p_0$. 

\begin{theorem}[Transport towards the empirical reduces distribution distance]
\label{thm:simple-alignment}
Let $T$ be a Brenier map from $q_0$ to $\hat p_0$ and let $\Phi$ be a Brenier map from $q_0$ to $p_0$. Define
\[
\beta \;:=\; \mathbb E_{x \sim q_0}\!\big\langle T(x) - x,\; x - \Phi(x)\big\rangle.
\]
Then for every $s \in [0,1]$,
\begin{equation}
W_2^2\big(\rho^\star_s,\, p_0\big) - W_2^2(q_0,\, p_0) \;\le\; s^2 W_2^2\big(q_0,\, \hat p_0 \big) + 2s\beta. \label{eq:simple-ddagger}
\end{equation}
\end{theorem}

The proof of this result is given in Appendix~\ref{app:simple}.

For $\rho^{\star}_s$ to have made progress towards the target distribution $p_0$ compared to $q_0$, we would like the term on the right-hand side of~\eqref{eq:simple-ddagger} to be negative. By Cauchy--Schwarz, $|\beta| \le W_2(q_0, p_0) \cdot W_2(q_0, \hat p_0)$, so we may define $\theta \in [0,\pi]$ via the following $\beta = -\cos\theta \cdot W_2(q_0, p_0) \cdot W_2(q_0, \hat p_0)$. Speaking imprecisely, $\theta$ captures the average angle between $\Phi(x)-x$ and $T(x)-x$, i.e.~between how the average $x \sim q_0$ is transported under the optimal transport to $p_0$ and to $\hat p_0$. When these have on average an acute angle, $\beta$ is negative, and for a good choice of $s$ the right-hand side of~\eqref{eq:simple-ddagger} is also negative. 
We gather this into the following corollary, providing simple conditions under which transporting from $q_0$ towards the proxy $\hat p_0$ brings us closer to $p_0$ compared to $q_0$.

\begin{corollary}[Condition for progress over $q_0$] \label{cor:better than q0}
If $\cos \theta >0$, there exists some $s \in (0,1)$ such that $W_2(q_0, p_0) > W_2(\rho^*_s, p_0)$. Under the stronger condition
 \begin{gather}
     \cos(\theta) > \frac{1}{2} \frac{W_2(q_0, \hat p_0)}{W_2(q_0, p_0)},
     \label{eq:condition_for_improvement_over_q}
 \end{gather}
we have that $W_2(q_0, p_0) > W_2(\rho^*_s, p_0)$ for all $s \in (0, 1)$, and for the condition to not be vacuous we need that $W_2(q_0, p_0)>{1 \over 2}W_2(q_0, \hat p_0).$
\end{corollary}

\begin{remark}
Bound~\eqref{eq:condition_for_improvement_over_q} implies an upper-bound on the angle $\theta$, i.e. $\theta < \cos^{-1}\left( \frac{1}{2} \frac{W_2(q_0, \hat p_0)}{W_2(q_0, p_0)} \right)$, so that all $\rho^\star_s$ on the geodesic from $q_0$ to $\hat p_0$ are closer to $p_0$ than $q_0$ is. The need for an upper bound on the angle is intuitive; we need that, on average, the direction we take to map a $q_0$ sample to a $p_0$ sample under the optimal coupling of these distributions is not too misaligned with the direction we take to map that same sample from $q_0$ to a sample of $\hat p_0$ under the optimal coupling of those distributions. Hence, transporting towards $\hat p_0$ takes us closer to $p_0$ compared to how far $q_0$ is from $p_0$. If we only want to beat $q_0$ for some $s$, then all we need is that this angle is at most $\pi/2$.
\end{remark}

Under the conditions of Corollary~\ref{cor:better than q0}, we understand when transporting the samples of $q_0$ towards the proxy of $\hat p_0$ is beneficial. But a question that remains is under what conditions the transported distribution $\rho^\star_s$ may achieves a lower distance than the empirical proxy itself. The following corollary identifies sufficient conditions for that to happen.

\begin{corollary}[Condition for progress over $\hat p_0$]
\label{cor:simple-alignment}
Assume WLOG $W_2(\hat p_0, p_0) \le W_2(q_0, p_0)$. 
If the following bound holds:
\begin{equation}
\frac{\sqrt{W^2_2( q_0, p_0) - W^2_2(\hat p_0, p_0)} }{W_2(q_0, p_0)}< \cos(\theta) < \frac{W_2(q_0, \hat p_0)}{W_2(q_0, p_0)}, \label{eq:double win condition}
\end{equation}
then there is an $s^*\in(0, 1)$ such that: $W_2(\rho^*_{s^*}, p_0) < W_2(\hat p_0, p_0) = \min\{W_2(\hat p_0, p_0) , W_2(q_0, p_0)\}$. For~\eqref{eq:double win condition} to not be vacuous we need that $W^2_2( q_0, p_0) \le W^2_2(\hat p_0, p_0) + W^2_2(q_0, \hat p_0)$. 
\end{corollary}

\begin{remark}[Geometric interpretation of strict improvement] The result above has the following interpretation:
\begin{itemize}
    \item \textbf{Lower bound (Alignment):} The transport map to $\hat p_0$ must point sufficiently close to the transport map to $p_0$. If the angle $\theta$ is too wide (i.e., $\cos\theta$ is too small), the interpolation path diverges and the minimum distance fails to drop below the cost of the empirical distribution $W_2(\hat p_0, p_0)$.
    \item \textbf{Upper bound (No overshooting):} The transport map to $\hat p_0$ cannot be too perfectly aligned relative to the distances involved. If $\cos\theta$ is too large, the optimal unconstrained step size $s_{\mathrm{free}}$ exceeds $1$. Because the interpolant is constrained to $s \in [0,1]$, the minimizer gets clamped at $s^\star = 1$, resulting in the exact reconstruction of $\hat p_0$ without strict improvement.
\end{itemize}
\end{remark}

\PROV{Rebuttal, reply to pftM, `Bounding FID Instead of Wasserstein Distance' (Gelbrich bound + Lipschitz embedding); the rebuttal promised `We will integrate this discussion into the next revision'}\ADDBEGIN \begin{remark}[From $W_2$ to FID and DINOv2 FD]
\label{rem:fid}
FID and DINOv2 FD are the squared $W_2$ distance between Gaussians fitted to the Inception-v3 or DINOv2 features $\phi(x)$ of two distributions. Fitting Gaussians cannot increase $W_2$~\citep{gelbrich1990formula}, so if $\phi$ is $L$-Lipschitz, $\mathrm{FD}_\phi(p, q) \le W_2^2(\phi_\# p, \phi_\# q) \le L^2\, W_2^2(p, q)$ (Appendix~\ref{app:fid}). The bounds of Theorem~\ref{thm:simple-alignment} and Corollaries~\ref{cor:better than q0} and~\ref{cor:simple-alignment} thus carry over to the FID and DINOv2 FD of $\rho^\star_s$ up to the factor $L^2$.
\end{remark}\ADDEND

\subsection{Practical considerations}
\label{sec:practical_details}

\paragraph{Implementations of the transport map.} The algorithm in Section \ref{sec:algorithm} requires a way to map between the OOD samples and the in-distribution samples from $p_0$, with the asymmetric aspect being that we have access to a lot more OOD samples than in-distribution samples. 
Our theoretical formulation further commits to a particular objective to be minimized when training this transport map, namely the objective of Eq. \eqref{eq:simple-reg-ot}. That said, even simple, imperfect ways of bringing the samples closer to $p_0$ should help, as we can always protect from mistakes of the transport map by adding more noise in Stage 2 of our algorithm (at the expense of being more wasteful with how we use the OOD samples).

Over the past few years, multiple methods have been proposed to map between two distributions without pairs, with notable examples being CycleGAN~\citep{zhu2017unpaired}, CycleDiffusion~\citep{cyclediffusion}, 
Schrodinger Bridges~\citep{liu20232, kim2023unpaired,bounoua2025learningmatchunpaireddata},
flow-matching~\citep{lipman2022flow, liu2022flow,meanti2025unsupervisedimaginginverseproblems}, and, more recently, drifting models~\citep{deng_generative_2026}. In this paper, we use \PROV{Rebuttal: reply to pftM, `Different Transport Maps' (CycleGAN, rectified flows), and reply to oZkX, additional clarification on theory vs. practice (`drifting ... an approximation (perhaps crude) of the optimal transport map'), reworded}\ADD{conditional} drifting models to perform this approximate mapping, \ADD{and} we \ADD{compare} \ADD{them} \ADD{with} \ADD{rectified} \ADD{flows} \ADD{and} \ADD{CycleGAN} \ADD{in} \ADD{Section~\ref{sec:ablations}}. We provide a detailed overview of Drifting models and how we use them to fit the transport map in Appendix Section \ref{sec:drifting_appendix}. \ADD{Our analysis concerns the regularized optimal transport map of Eq.~\eqref{eq:simple-reg-ot}, whose properties we can characterize, unlike those of a map learned by gradient descent on the drifting objective; we treat the latter as a practical, and possibly crude, approximation of the former.}
\ifreview\par{\color{delcolor}\footnotesize\textsf{[Submission version:]} Over the past few years, multiple methods have been proposed to map between two distributions without pairs, with notable examples being CycleGAN~\citep{zhu2017unpaired}, CycleDiffusion~\citep{cyclediffusion}, 
Schrodinger Bridges~\citep{liu20232, kim2023unpaired,bounoua2025learningmatchunpaireddata},
flow-matching~\citep{lipman2022flow, liu2022flow,meanti2025unsupervisedimaginginverseproblems}, and, more recently, drifting models~\citep{deng_generative_2026}. In this paper, we use drifting models to perform this approximate mapping, but we expect our findings to generalize to other mapping methods. We provide a detailed overview of Drifting models and how we use them to fit the transport map in Appendix Section \ref{sec:drifting_appendix}.}\par\fi

\paragraph{Controlling (over-) fitting to $\hat p_0$.} \PROV{Submission paragraph condensed for the page budget (full text in App. B.3) + rebuttal, reply to oZkX, additional clarification: `overfitting only happens at regimes with extreme clean data scarcity'}\ADD{With} limited samples from $p_0$, \ADD{the transport map} can overfit to $\hat p_0$ \ADD{instead} \ADD{of} \ADD{making} progress towards \ADD{$p_0$,} \ADD{as} generative models memorize \ADD{small} training sets~\citep{somepalli2023diffusion, somepalli2023understanding, kadkhodaie2024generalization, shah2025does, kamb2025an, lukoianov2025locality, raoof2024infilling}. Our analysis controls this \ADD{through} the parameter \ADD{$s$} of Eq.\ADD{~}\eqref{eq:simple-reg-ot}. In practice, conditional models like \ADD{ours} collapse much less to the target than unconditional \ADD{ones,} \ADD{we} \ADD{only} \ADD{observed} overfitting to \ADD{$\hat p_0$} \ADD{when} \ADD{clean} \ADD{data} \ADD{was} \ADD{extremely} \ADD{scarce}, \ADD{and} it \ADD{can be mitigated} by \ADD{the} model \ADD{size}, early stopping or \ADD{data} \ADD{augmentation} \ADD{(Appendix~\ref{sec:appendix:overfitting})}.
\ifreview\par{\color{delcolor}\footnotesize\textsf{[Submission version:]} \paragraph{Controlling (over-) fitting to $\hat p_0$.} An important risk in our approach is that when we fit the transport map with limited samples from $p_0$, we can overfit to the empirical distribution $\hat p_0$ and not make meaningful progress towards the underlying continuous density. Indeed, generative models have been shown to memorize their training sets, especially when the sample size is small~\citep{somepalli2023diffusion, somepalli2023understanding, kadkhodaie2024generalization, shah2025does, kamb2025an, lukoianov2025locality, raoof2024infilling}. Our theoretical analysis controls this overfitting behavior via the $s$ parameter in the regularized optimal transport problem of Eq. \eqref{eq:simple-reg-ot}. In practice, we find that conditional models (like the ones we fit) collapse much less to the target distribution than their unconditional counterparts. We also note that while fully controlling the overfitting to the empirical as our theory requests is impossible, there are some practical ways to mitigate it by selecting appropriate model sizes, early stopping the training, or by augmenting the training set. That said, we did not find the need for such extensive regularizations. We provide all of our experimental parameters in Appendix Section \ref{sec:appendix:training-details}.}\par\fi

\PROV{Rebuttal, reply to oZkX, additional clarification `When should practitioners expect the transport map to succeed or fail?' (factors (a)-(d), dogs vs. foxes) + submission Limitations (transport errors need more noise, up to filtering)}\ADDBEGIN \paragraph{When does transport help?} The benefit of our method depends on (a) the number of clean samples, (b) the distance between $q_0$ and $p_0$, (c) the transport family, and (d) $\sigma(t_{\mathrm{min}})$. More clean samples and smaller shifts give a more accurate map (Section~\ref{sec:ablations} ablates (a)--(c)), and noise masks the remaining errors, so a worse map needs a larger $\sigma(t_{\mathrm{min}})$, up to discarding the OOD samples. Factor (b) is the hardest to quantify in advance: it is unclear, \eg, whether dogs or foxes are closer to cats.\ADDEND

\PROV{Rebuttal: reply to pftM, `Sweeping for the Optimal Noise Level', and reply to oZkX, `Efficient Noise Threshold Selection' (proxy with model-All / model-HQFT, Spearman 0.7 and 1.0, costs); first sentences from the submission; classifier `too high' is Adrian's wording}\ADDBEGIN \paragraph{Selecting $\sigma(t_{\mathrm{min}})$.} Perhaps the most important hyperparameter in our method is the amount of noise $\sigma_{\min} := \sigma(t_{\mathrm{min}})$ added to the transported samples: setting it too high wastes the OOD samples, and setting it too low propagates errors of the transport map to the diffusion prior. In our experiments, we sweep it by training a model for each candidate value (Figure~\ref{fig:controlled-corruption-blur-sweep}), which is expensive. A cheap alternative selects it at inference time with two networks that standard pipelines already train (Algorithm~\ref{alg:self-cleaning}): a model pretrained on all the data and its fine-tune on the clean samples (HQ fine-tuning). Sampling with the former above a threshold $\sigma_{\mathrm{th}}$ and with the latter below it stands in for a model trained with $\sigma_{\min} = \sigma_{\mathrm{th}}$. One then picks the best threshold on a grid and fine-tunes the pretrained model at this $\sigma_{\min}$, which adds only the transport, the sweep and one fine-tuning run to a standard pipeline of pretraining and HQ fine-tuning. On blur, this sweep selects the same $\sigma_{\min}$ as training for both FID and DINOv2 FD, with Spearman rank correlations of 0.7 and 1.0 to the trained models (Appendix~\ref{sec:appendix:sigma-proxy}). The classifier-based estimate of~\citep{omni}, the lowest noise level at which a noise-conditional classifier confuses clean and OOD samples, was too high in our experiments.\ADDEND

\PROV{The rebuttal's proxy procedure (reply to pftM / oZkX) written as an algorithm: model-All, model-HQFT, inference sweep, one more fine-tuning at the selected sigma\_min}\ADDBEGIN \begin{algorithm}[t]\ADDON
\caption{\methodname training, including the selection of $\sigma_{\min}$.}
\label{alg:self-cleaning}
\footnotesize
\textbf{Input:} clean samples $\mathcal D_{p_0}$, OOD samples $\mathcal D_{q_0}$, grid $\mathcal S$ of candidate thresholds, including $0$ and $\infty$.
\begin{enumerate}[leftmargin=*, nosep]
    \item \textbf{Transport:} train a conditional drifting model $T$ from $\mathcal D_{q_0}$ to $\mathcal D_{p_0}$; $\mathcal D_T \gets \{T(y) : y \in \mathcal D_{q_0}\}$.
    \item \textbf{Pretrain:} train $\theta_{\mathrm{pre}}$ on $\mathcal D_{p_0} \cup \mathcal D_T$ (Eq.~\ref{eq:x0_objective}).
    \item \textbf{HQ fine-tune:} $\theta_{\mathrm{hq}} \gets$ fine-tune $\theta_{\mathrm{pre}}$ on $\mathcal D_{p_0}$.
    \item \textbf{Sweep:} for each $\sigma_{\mathrm{th}} \in \mathcal S$, generate samples with $\theta_{\mathrm{pre}}$ at noise levels $\sigma > \sigma_{\mathrm{th}}$ and $\theta_{\mathrm{hq}}$ at $\sigma \le \sigma_{\mathrm{th}}$; set $\sigma_{\min}$ to the $\sigma_{\mathrm{th}}$ with the best metric (\eg, the lowest FID).
    \item \textbf{Ambient fine-tune:} $\theta \gets$ fine-tune $\theta_{\mathrm{pre}}$ as in step 3, on $\mathcal D_{p_0}$ at all noise levels (Eq.~\ref{eq:x0_objective}) and on $\mathcal D_T$ only at $\sigma > \sigma_{\min}$ (Eq.~\ref{eq:ambient}).
\end{enumerate}
\textbf{Output:} $\theta$.
\end{algorithm}\ADDEND

\ifreview\begingroup\color{delcolor}\PROV{Submission paragraph replaced by the rebuttal's inference-time proxy (reply to pftM Q2 and oZkX)}\paragraph{Detecting $\sigma(t_{\mathrm{min}})$.} Perhaps the most important hyperparameter in our method is the amount of noise we need to add to the transported samples before we start the training. After this parameter, $\sigma(t_{\mathrm{min}})$ is selected, transported samples are only used at noise levels $t: \sigma(t) \geq \sigma(t_{\mathrm{min}})$ during the training of the diffusion prior. Miscalibrating this parameter has detrimental effects. Setting it too high is wasteful, as we don't fully leverage the OOD samples. Setting it too low can lead to propagation of errors from the transport map to the diffusion prior. This effect is visualized in Figure \ref{fig:controlled-corruption-blur-sweep}. For the best results, this hyperparameter needs to be swept together with other training variables such as learning rate and batch size. That said, it is possible to estimate the optimal value of this parameter by training a single diffusion-type classifier~\citep{classifier_guidance} that takes as input noisy images $W_t$ and predicts whether they came from the in-distribution or OOD set. With such a model, $\sigma(t_{\mathrm{min}})$ becomes the minimal amount of noise required to confuse the classifier. This approach has been proposed and applied in~\citep{omni}.\endgroup\fi

\section{Experiments}
\label{sec:experiments}
We now proceed to experimentally validate our method. We try three different sets of experiments: removing synthetic corruptions from ImageNet (Section \ref{sec:synthetic_corruptions}), leveraging data from a different class (Section \ref{sec:experiments_ood}), and increasing the quality of a generative model without additional data (Section \ref{sec:experiments_poor_aesthetics}). \PROV{Rebuttal, reply to oZkX: `For all our experiments in the main paper we swept the optimal value'; the proxy check on blur is the rebuttal's (reply to pftM)}\ADD{We also ablate the transport stage (Section~\ref{sec:ablations}). In the ImageNet experiments, we select $\sigma_{\min}$ by training a model for each candidate value; Appendix~\ref{sec:appendix:sigma-proxy} shows that the cheaper two-network inference-based sweep of Algorithm~\ref{alg:self-cleaning} selects the same values on blur.}
\ifreview\par{\color{delcolor}\footnotesize\textsf{[Submission version:]} \textbf{Experiments}

We now proceed to experimentally validate our method. We try three different sets of experiments: removing synthetic corruptions from ImageNet (Section \ref{sec:synthetic_corruptions}), leveraging data from a different class (Section \ref{sec:experiments_ood}), and increasing the quality of a generative model without additional data (Section \ref{sec:experiments_poor_aesthetics}).}\par\fi

\subsection{Learning generative models with synthetic corruptions}
\label{sec:synthetic_corruptions}

We begin with synthetic corruptions to test our approach and gain some intuition. Specifically, we take the ImageNet training set and artificially corrupt a very large part of it (90\%) with some degradation function. The goal is to use the mixture of $90\%$ degraded ImageNet and $10\%$ clean ImageNet and get a strong generative model that approximates the performance of training on $100\%$ clean ImageNet, without assuming any knowledge of the degradation function.

\paragraph{Baselines.}
We compare our method with four baselines: (1) the filtering approach, which only trains on the 10\% clean data, (2) the class-conditional approach, which trains on all data conditioning on the corruption label and uses only the clean label during inference, (3) the fine-tuning approach \PROV{Naming only: `HQ fine-tuning', as in the tables}\ADD{(HQ fine-tuning)}, which pre-trains on all data then fine-tunes on the filtered subset, (4) and finally Ambient Omni \cite{omni}. We also include the skyline for training on 100\% clean data for reference.
\ifreview\par{\color{delcolor}\footnotesize\textsf{[Submission version:]} \paragraph{Baselines.}
We compare our method with four baselines: (1) the filtering approach, which only trains on the 10\% clean data, (2) the class-conditional approach, which trains on all data conditioning on the corruption label and uses only the clean label during inference, (3) the fine-tuning approach, which pre-trains on all data then fine-tunes on the filtered subset, (4) and finally Ambient Omni \cite{omni}. We also include the skyline for training on 100\% clean data for reference. }\par\fi

\begin{figure}[!htp]
    \centering
    \PROV{New Fig. 3 promised to oZkX (`The comparison to Ambient Diffusion Omni is somewhat hard to inspect visually'): figure, rows and caption from the rebuttal}\ADD{\includegraphics[width=\linewidth, height=0.85\textheight, keepaspectratio]{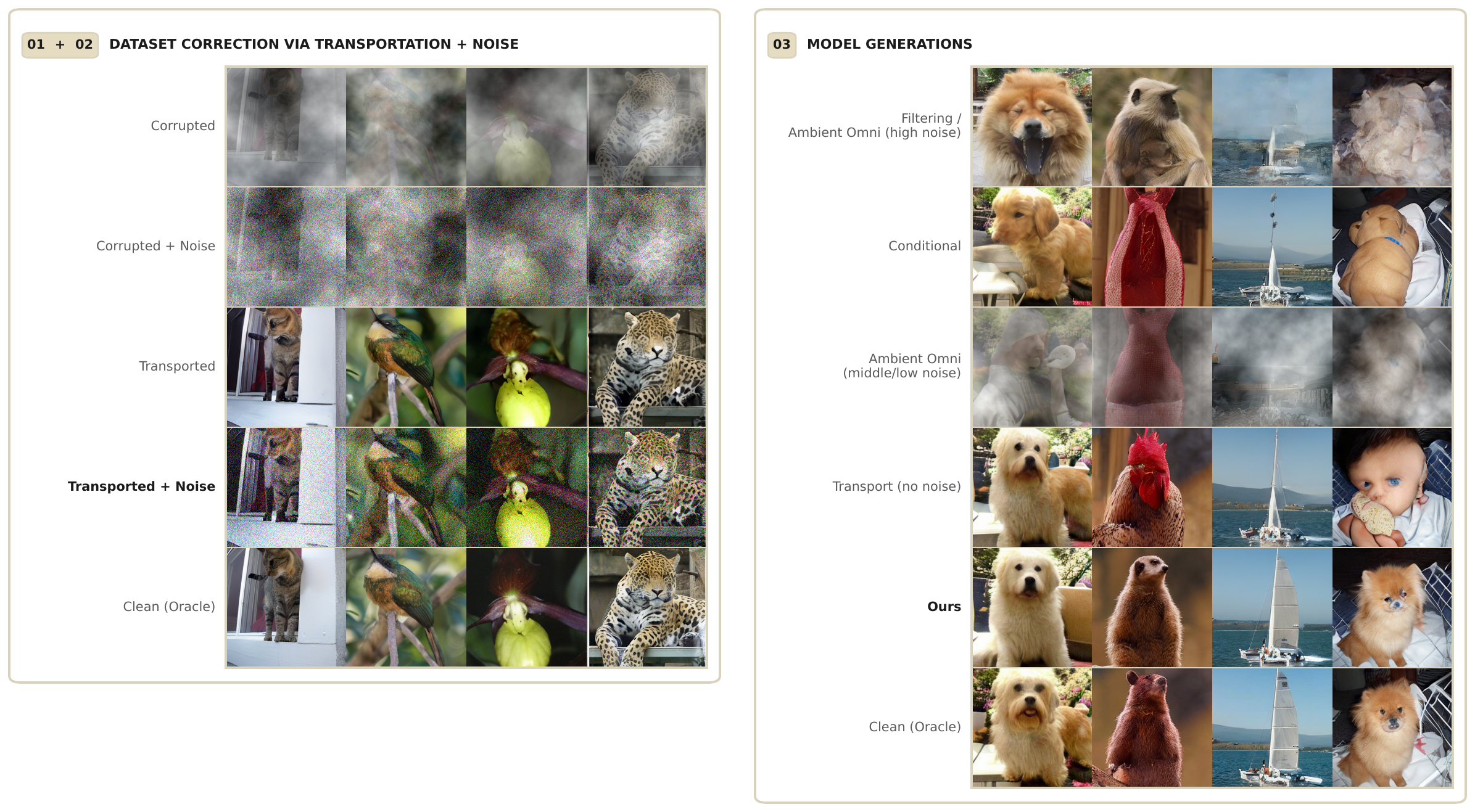}}
    \vspace{-1em}
    \caption{Visualization of dataset correction (left) and generations by different approaches \ADD{for the same seeds} (right) \ADD{in the 90\% fog setting}. \small{Transported images (left, row \ADD{3}) exhibit artifacts, which we ``erase'' using noise (left, row \ADD{4})\ADD{;} the \ADD{same} \ADD{noise does not mask the fog} (left, row \ADD{2}). \ADD{The} FID of the corrupted data is 64.35, that of the transported data \ADD{3.86.} \ADD{Ambient Omni reduces to filtering at high noise (right, row 1) and generates fog at middle or low noise (right, row 3)}. \methodname achieves better generations than \ADD{the} \ADD{other} \ADD{methods} \ADD{shown}.}}
    \vspace{-0.5em}
    \label{fig:controlled-corruption-fog-visual-comparison}
\ifreview\par\medskip{\color{delcolor}\footnotesize\textsf{[Submission version:]}}\par{\color{delcolor}\footnotesize 
    \centering
    \par{\footnotesize\textsf{Submission figure:}}\par\includegraphics[width=0.5\linewidth]{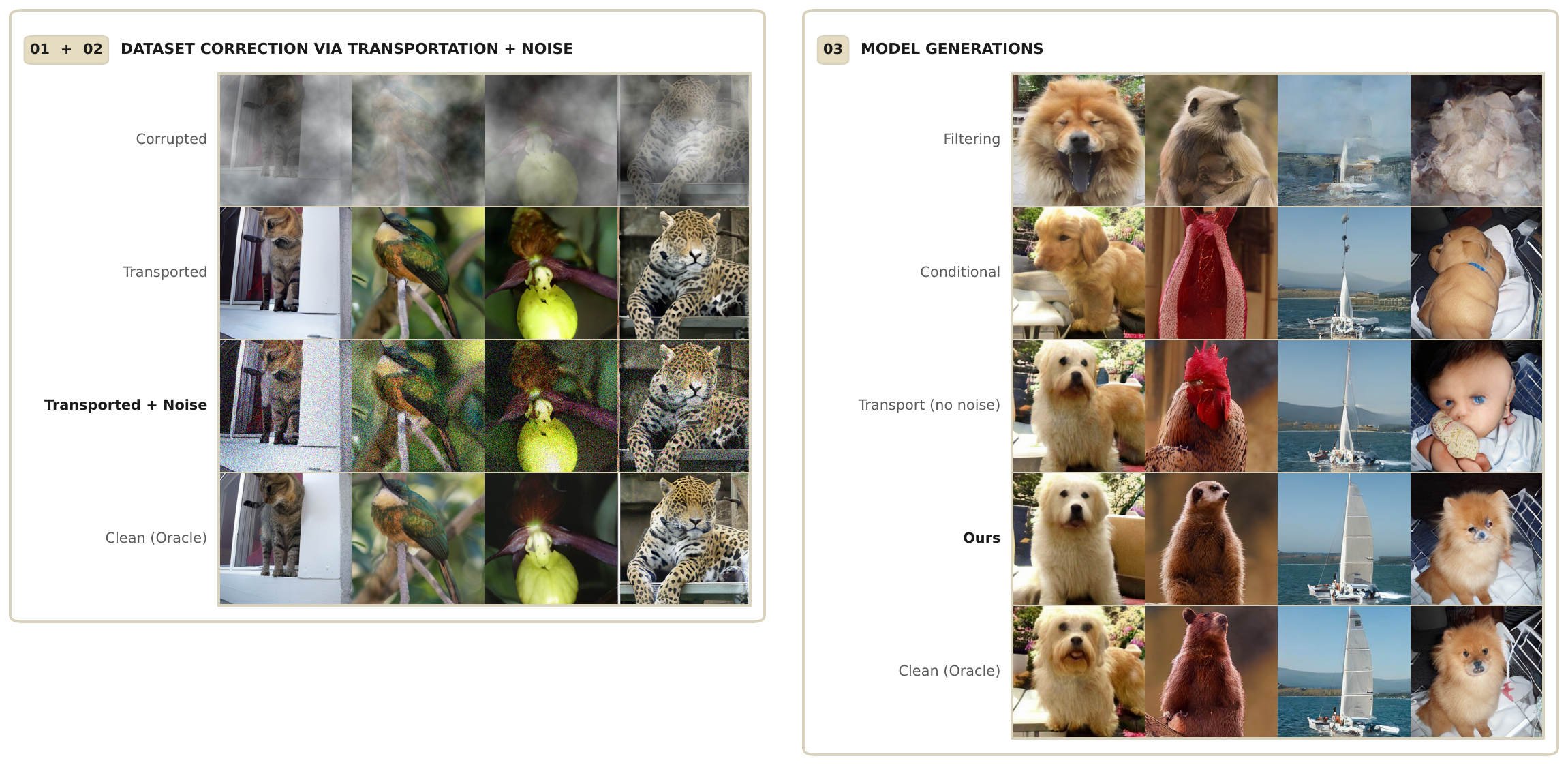}\par
    \vspace{-1em}
    \textit{Visualization of dataset correction (left) and generations by different approaches (right). \small{Transported images (left, row 2) exhibit visible artifacts, which we ``erase'' using noise (left, row 3). These artifacts are much less significant than the original corruption (left, row 1). This is confirmed quantitatively via FID: the FID of the corrupted data is 64.35, while that of the transported data is 3.86. \methodname achieves better generations than filtering, quality conditioning, and training on transported images without noise.}}
    \vspace{-0.5em}
    
}\fi
\end{figure}

\PROV{Wording only}\paragraph{Low frequency fog corruption.}
\label{sec:synthetic_corruptions:fog}
The first corruption we try is fog corruption. Specifically, the degradation operator blends a black-and-white fractal pattern with the image affecting its mean pixel statistics. Examples of this corruption are given in Figure \ref{fig:controlled-corruption-fog-visual-comparison} (Row 1, left). Results for all baselines and our approach are given in Table \ref{tab:controlled-corruption-fog-performance-comparison} and visual generations for the same seeds in Figure \ref{fig:controlled-corruption-fog-visual-comparison}.
\ifreview\par{\color{delcolor}\footnotesize\textsf{[Submission version:]} \paragraph{Low frequency fog corruption.}

The first corruption we try is fog corruption. Specifically, the degradation operator blends a black-and-white fractal pattern with the image affecting its mean pixel statistics. Examples of this corruption are given in Figure \ref{fig:controlled-corruption-fog-visual-comparison} (Row 1, left). Results for all baselines and our approach are given in Table \ref{tab:controlled-corruption-fog-performance-comparison} and visual generations for the same seeds are given in Figure \ref{fig:controlled-corruption-fog-visual-comparison}.}\par\fi

Starting with the filtering baseline, we observe that it achieves a high FID score (large distance to the target distribution), the highest memorization ($23\%$ of the images are memorized), and the lowest diversity (Vendi). Figure \ref{fig:controlled-corruption-fog-visual-comparison} further shows that the filtering baseline produces low-quality images.
Ambient Diffusion Omni~\citep{omni} achieves the exact same score as the filtering approach, confirming our intuition that this method is not suitable for low-frequency corruptions\PROV{Omni explanation from the rebuttal, reply to oZkX (`additive noise does not mask the fog corruption unless the amount added approaches infinity ... generates foggy images'), reworded}\ADD{: noise masks the fog only as it approaches infinity, where Omni discards the foggy images and reduces to filtering; at lower noise, it generates fog (Figure~\ref{fig:controlled-corruption-fog-visual-comparison}, row 3, right)}. Indeed, after sweeping the parameter $\sigma_{\mathrm{min}}$ for Omni, we found that for the optimal noise level, the fog-images are used by less than $0.001\%$ of the diffusion updates. The two heuristic baselines, high-quality finetuning and conditioning on the corruption label, achieve remarkably stronger results.
\ifreview\par{\color{delcolor}\footnotesize\textsf{[Submission version:]} Starting with the filtering baseline, we observe that it achieves a high FID score (large distance to the target distribution), the highest memorization ($23\%$ of the images are memorized), and the lowest diversity (Vendi). Figure \ref{fig:controlled-corruption-fog-visual-comparison} further shows that the filtering baseline produces low-quality images. 
Ambient Diffusion Omni~\citep{omni} achieves the exact same score as the filtering approach, confirming our intuition that this method is not suitable for low-frequency corruptions. Indeed, after sweeping the parameter $\sigma_{\mathrm{min}}$ for Omni, we found that for the optimal noise level, the fog-images are used by less than $0.001\%$ of the diffusion updates. The two heuristic baselines, high-quality finetuning and conditioning on the corruption label, achieve remarkably stronger results. }\par\fi

Yet, our approach, \methodname, achieves even better results, outperforming the baselines by a large margin. We further note that the optimal $\sigma_{\mathrm{min}}$ for this corruption level is \PROV{Submission paragraph + one sentence from the rebuttal, reply to oZkX, `Explanation of Strong Experimental Performance'; 0.15 corrected to 0.06 to match Table 1 and 0.40 written as 0.397 (approved by Adrian)}\ADD{$0.397$}, confirming that both the transport map (Stage 1) and the noising (Stage 2) are essential for our algorithm. Figure \ref{fig:controlled-corruption-fog-visual-comparison} (left) shows that the transport map gets rid of the fog corruption but introduces mild image artifacts. The noising process erases those artifacts, allowing the model to learn better. \ADD{The transported data have a much better FID than the foggy data because fog destroys little information about the clean image but perturbs its features strongly (Appendix~\ref{sec:appendix:fid-transported}).}
Remarkably, \methodname is only within \ADD{$0.06$} FID points from the clean training oracle. Visual generations in Figure \ref{fig:controlled-corruption-fog-visual-comparison} (right) further show that for the same seed, our method and the clean oracle produce very close generations, which implies that the true underlying score function is well approximated.
\ifreview\par{\color{delcolor}\footnotesize\textsf{[Submission version:]} Yet, our approach, \methodname, achieves even better results, outperforming the baselines by a large margin. We further note that the optimal $\sigma_{\mathrm{min}}$ for this corruption level is $0.40$, confirming that both the transport map (Stage 1) and the noising (Stage 2) are essential for our algorithm. Figure \ref{fig:controlled-corruption-fog-visual-comparison} (left) shows that the transport map gets rid of the fog corruption but introduces mild image artifacts. The noising process erases those artifacts, allowing the model to learn better.
Remarkably, \methodname is only within $0.15$ FID points from the clean training oracle. Visual generations in Figure \ref{fig:controlled-corruption-fog-visual-comparison} (right) further show that for the same seed, our method and the clean oracle produce very close generations, which implies that the true underlying score function is well approximated.}\par\fi

\begin{table}[!htp]\PROV{Caption: error bars are inference-redundancy standard deviations, as in the submission. Added by Adrian for the camera-ready: Self-Cleaning row at sigma\_min = 0.186 (three seed sets evaluated on local GPUs; memorization and Vendi from the stored dgm-eval outputs of that run); the submission's Self-Cleaning row is that model fine-tuned with sigma\_min = 0.397, relabeled `+ fine-tuning'; sigma\_min written with three decimals}
    \centering
    \caption{Performance comparison for the fog corruption (90\%) setting. \small{\ADD{FID and DINOv2 FD: mean $\pm$ standard deviation over sets of generated samples with different seeds (Appendix~\ref{sec:appendix:error-bars}). \methodname~+ fine-tuning: the $\sigma_{\min} = 0.186$ model fine-tuned with $\sigma_{\min} = 0.397$.}}}
    \label{tab:controlled-corruption-fog-performance-comparison}
    \resizebox{\textwidth}{!}{%
\begin{tabular}{l c c c c c c c}
    \toprule
    \textbf{Method} & $\boldsymbol{\sigma_{\min}}$ & \textbf{FID} $\downarrow$ & \textbf{Val FID} $\downarrow$ & \textbf{DINOv2 FD} $\downarrow$ & \textbf{DINOv2 FD Val} $\downarrow$ & \textbf{Memorization (sim > 0.8)} $\downarrow$ & \textbf{Vendi Score} $\uparrow$ \\
    \midrule
    Filtering          & $\infty$ & $72.48 \pm 0.25$ & $70.08 \pm 0.27$ & $742.74 \pm 1.91$ & $748.84 \pm 2.02$ & $0.2362$ & $212.99$ \\
    HQ Finetuning      & $\infty$ & $18.73 \pm 0.05$ & $17.37 \pm 0.04$ & $330.70 \pm 1.02$ & $341.52 \pm 1.02$ & $0.1286$ & $544.90$ \\
    Conditional        & \ADD{0.000} & $15.38 \pm 0.05$ & $13.37 \pm 0.04$ & $353.21 \pm 1.08$ & $361.50 \pm 1.17$ & $\mathbf{0.1020}$ & $512.14$ \\
    \ADD{Ambient Omni}       & $\to \infty$ & $72.48 \pm 0.25$ & $70.08 \pm 0.27$ & $742.74 \pm 1.91$ & $748.84 \pm 2.02$ & $0.2362$ & $212.99$ \\
    \ADD{\methodname~(Ours)} & \ADD{0.186} & \ADD{$11.25 \pm 0.03$} & \ADD{$10.01 \pm 0.01$} & \ADD{$353.46 \pm 1.15$} & \ADD{$363.07 \pm 1.05$} & \ADD{$0.1240$} & \ADD{$498.92$} \\
    \ADD{\methodname~+ fine-tuning (Ours)} & \ADD{0.397} & $\mathbf{10.19 \pm 0.07}$ & $\mathbf{9.39 \pm 0.07}$ & $\mathbf{288.15 \pm 0.83}$ & $\mathbf{299.12 \pm 0.88}$ & $0.1684$ & $\mathbf{546.80}$ \\
    \hline \hline \\[-2ex]
    \rowcolor{gray!20}
    All clean          & \ADD{0.000} & $10.13 \pm 0.06$ & $9.73 \pm 0.06$ & $219.43 \pm 0.58$ & $231.49 \pm 0.57$ & $0.2196$ & $608.39$ \\
    \bottomrule
\end{tabular}
}
\ifreview\par\medskip{\color{delcolor}\footnotesize\textsf{[Submission version:]}}\par{\color{delcolor}\footnotesize 
    \centering
    \textit{Performance comparison for the fog corruption (90\%) setting.}
    
    \resizebox{\textwidth}{!}{
    \begin{tabular}{l c c c c c c c}
        \toprule
        \textbf{Method} & $\boldsymbol{\sigma_{\min}}$ & \textbf{FID} $\downarrow$ & \textbf{Val FID} $\downarrow$ & \textbf{DINOv2 FD} $\downarrow$ & \textbf{DINOv2 FD Val} $\downarrow$ & \textbf{Memorization (sim > 0.8)} $\downarrow$ & \textbf{Vendi Score} $\uparrow$ \\
        \midrule
        Filtering          & $\infty$ & $72.48 \pm 0.25$ & $70.08 \pm 0.27$ & $742.74 \pm 1.91$ & $748.84 \pm 2.02$ & $0.2362$ & $212.99$ \\
        HQ Finetuning      & $\infty$ & $18.73 \pm 0.05$ & $17.37 \pm 0.04$ & $330.70 \pm 1.02$ & $341.52 \pm 1.02$ & $0.1286$ & $544.90$ \\
        Conditional        & 0.00 & $15.38 \pm 0.05$ & $13.37 \pm 0.04$ & $353.21 \pm 1.08$ & $361.50 \pm 1.17$ & $\mathbf{0.1020}$ & $512.14$ \\
        \multirow{1}{*}{Ambient Omni}
                            & $\to \infty$ & $72.48 \pm 0.25$ & $70.08 \pm 0.27$ & $742.74 \pm 1.91$ & $748.84 \pm 2.02$ & $0.2362$ & $212.99$ \\
        \multirow{1}{*}{\methodname~(Ours)}
                           & 0.40 & $\mathbf{10.19 \pm 0.07}$ & $\mathbf{9.39 \pm 0.07}$ & $\mathbf{288.15 \pm 0.83}$ & $\mathbf{299.12 \pm 0.88}$ & $0.1684$ & $\mathbf{546.80}$ \\
        \hline \hline \\[-2ex]
        \rowcolor{gray!20}
        All clean          & 0.00 & $10.13 \pm 0.06$ & $9.73 \pm 0.06$ & $219.43 \pm 0.58$ & $231.49 \pm 0.57$ & $0.2196$ & $608.39$ \\
        \bottomrule
    \end{tabular}
    }
}\fi
\end{table}

\begin{figure}\PROV{Typo fix only (`even in for')}
    \centering
    \includegraphics[width=0.45\linewidth]{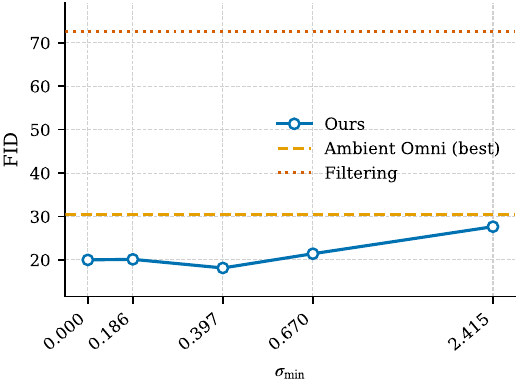}
    \includegraphics[width=0.45\linewidth]{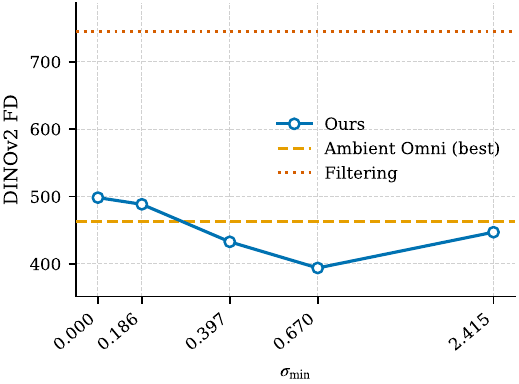}
    \caption{FID (left) and DINOv2 FD (right) as a function of $\sigma_\text{min}$ for our method compared to the best result by Ambient Omni and the filtering approach in the 90\% blur corruption setting. \small{As seen, our method obtains better results than Ambient Omni even for high-frequency corruptions. The optimal value for FID seems to be $\sigma_{\text{min}}=0.397$, corresponding to using low-quality data for 70\% of diffusion times, while that for DINOv2 FD seems to be $\sigma_{\text{min}}=0.670$, corresponding to using low-quality data for 50\% of diffusion times.}}
    \label{fig:controlled-corruption-blur-sweep}
\ifreview\par\medskip{\color{delcolor}\footnotesize\textsf{[Submission version:]}}\par{\color{delcolor}\footnotesize 
    \centering
    \par{\footnotesize\textsf{Submission figure:}}\par\includegraphics[width=0.5\linewidth]{figures/controlled_experiments/blur/fid.pdf}\par
    \par{\footnotesize\textsf{Submission figure:}}\par\includegraphics[width=0.5\linewidth]{figures/controlled_experiments/blur/dino_fd.pdf}\par
    \textit{FID (left) and DINOv2 FD (right) as a function of $\sigma_\text{min}$ for our method compared to the best result by Ambient Omni and the filtering approach in the 90\% blur corruption setting. \small{As seen, our method obtains better results than Ambient Omni even in for high-frequency corruptions. The optimal value for FID seems to be $\sigma_{\text{min}}=0.397$, corresponding to using low-quality data for 70\% of diffusion times, while that for DINOv2 FD seems to be $\sigma_{\text{min}}=0.670$, corresponding to using low-quality data for 50\% of diffusion times.}}
    
}\fi
\end{figure}

\paragraph{High frequency blur corruption.}
\label{sec:synthetic_corruptions:blur}
Having established the superiority of our approach over Ambient Diffusion Omni in low-frequency corruptions, we now target the Gaussian blur corruption\PROV{Submission paragraph shortened for the page budget; same claim}\ADD{,} \ADD{which} eliminates high-frequency details but does not affect structural properties of the image. To our surprise, our method outperforms~\citep{omni} in this corruption as well. Results for different \ADD{$\sigma_{\mathrm{min}}$} values are given in Figure \ref{fig:controlled-corruption-blur-sweep}. Our improvement, although less dramatic than in the case of fog corruption, shows that decoupling the data-correction step from the training of the generative prior is a better approach for handling corruptions than~\citep{omni} even for high-frequency corruptions.
\ifreview\par{\color{delcolor}\footnotesize\textsf{[Submission version:]} \vspace{-1em}
\paragraph{High frequency blur corruption.}

Having established the superiority of our approach over Ambient Diffusion Omni in low-frequency corruptions, we now target high-frequency corruptions too. We proceed to measure the performance of our method against~\citep{omni} in the Gaussian blur corruption that eliminates high-frequency details, but does not affect structural properties of the image. To our surprise, our method outperforms~\citep{omni} in this corruption as well. Results for different $\sigma_{t_{\mathrm{min}}}$ values are given in Figure \ref{fig:controlled-corruption-blur-sweep}. Our improvement, although less dramatic than in the case of fog corruption, shows that decoupling the data-correction step from the training of the generative prior is a better approach for handling corruptions than~\citep{omni} even for high-frequency corruptions.}\par\fi

\PROV{Rebuttal: reply to uygY, `Systematic Noise Ablation', reply to oZkX, `Transport + Noise vs. Transport-Only Ablation' (fog 11.12/371.91 vs 10.19/288.15) and `Robustness of the Parameter' (blur, 0.186-0.670, beats Omni for sigma >= 0.397)}\ADDBEGIN \paragraph{Transport versus noise.} Table~\ref{tab:ablation-matched} compares training on the transported data at all noise levels (transport only, $\sigma_{\min} = 0$) with \methodname. Noise improves over transport alone for both corruptions (for fog, FID $11.12 \to 10.19$ and DINOv2 FD $371.91 \to 288.15$), and improves diversity on AFHQ (Table~\ref{tab:ood-dog-to-cat-performance-comparison}). The results are robust to $\sigma_{\min}$ (Figure~\ref{fig:controlled-corruption-blur-sweep}): for blur, FID is nearly flat for $\sigma_{\min}$ between 0.186 and 0.670 (transported data used at 90\% to 50\% of the noise levels), and DINOv2 FD beats Ambient Omni for all $\sigma_{\min} \geq 0.397$. A sweep thus pays off, but $\sigma_{\min}$ need not be precise to beat Ambient Omni.\ADDEND

\PROV{Rebuttal numbers: fog transport-only (reply to uygY / oZkX); blur rows are the `True Training' column of the proxy table (reply to pftM); fog sigma\_min written as 0.397}\ADDBEGIN \begin{table}[!htp]\ADDON
    \centering
    \caption{Transport only ($\sigma_{\min} = 0$) versus transport + noise (90\% fog and blur). \small{Blur: the FID and DINOv2 FD optima of Figure~\ref{fig:controlled-corruption-blur-sweep}.}}
    \label{tab:ablation-matched}
    \small
\begin{tabular}{l l c c c}
    \toprule
    & \textbf{Method} & $\boldsymbol{\sigma_{\min}}$ & \textbf{FID} $\downarrow$ & \textbf{DINOv2 FD} $\downarrow$ \\
    \midrule
    \multirow{2}{*}{Fog}  & Transport only                  & 0.000 & 11.12          & 371.91          \\
                          & Transport + noise (\methodname) & 0.397 & \textbf{10.19} & \textbf{288.15} \\
    \midrule
    \multirow{3}{*}{Blur} & Transport only                  & 0.000 & 20.00          & 498.29          \\
                          & \multirow{2}{*}{Transport + noise (\methodname)} & 0.397 & \textbf{18.14} & 432.69 \\
                          &                                 & 0.670 & 21.42          & \textbf{393.88} \\
    \bottomrule
\end{tabular}

\end{table}\ADDEND

\vspace{-0.5em}
\subsection{Learning generative models by leveraging data from another class}
\label{sec:experiments_ood}

In this section, we test our method for learning generative models using data that comes from a different class. We set up this experiment by using AFHQ~\citep{afhq} cats as the target distribution and AFHQ dogs as the out-of-distribution data. The question then becomes whether dog samples can help us train a generative model for cats.

The authors in~\citep{omni} show that the noise level to merge these two classes is effectively infinity, and they only focus on extracting crops that can be used for high-frequency details during training. We hereby ask whether our transport map-based approach permits using out-of-distribution data to meaningfully learn low-frequencies from the target distribution. \PROV{Rebuttal, reply to uygY, `Dogs and Cats Experiment with No Transport' (three alternatives), summarized; wording by Adrian}\ADD{Without transport, the dogs can only be effectively used with a species label, which is the Conditional baseline of Table~\ref{tab:ood-dog-to-cat-performance-comparison}. Adding dogs without labels leads to the model generating dogs when we want cats, and using Ambient Omni leads to the same unless the added noise is infinite, \ie, filtering out the dogs (Appendix~\ref{sec:appendix:dogs-no-transport}).}
\ifreview\par{\color{delcolor}\footnotesize\textsf{[Submission version:]} The authors in~\citep{omni} show that the noise level to merge these two classes is effectively infinity, and they only focus on extracting crops that can be used for high-frequency details during training. We hereby ask whether our transport map-based approach permits using out-of-distribution data to meaningfully learn low-frequencies from the target distribution.}\par\fi

First, we train the transport map to go from dogs to cats, in the same way we go from corrupted to clean data. The transport map keeps common traits while substituting novel cat-like traits for the exclusively dog-like traits. Second, we train a diffusion model on original cats and the generated dogs-to-cat set with noise injected to avoid propagating transport errors. As seen in Table \ref{tab:ood-dog-to-cat-performance-comparison}, our model gains meaningful diversity over both the filtering and class-conditional baselines while having equivalent class alignment and just slightly smaller aesthetic score \citep{schuhmann2022improvedaesthetic}. \PROV{Rebuttal: reply to uygY, `Table 2 training redundancy' (3 training seeds, Welch p = 0.017 / 0.0006 / 0.80) and `Systematic Noise Ablation' (sigma\_min = 0.094 vs. 0)}\ADD{Over 3 training seeds (Welch's $t$-test, Table~\ref{tab:afhq-training-seeds}), the Vendi gain over Conditional ($p = 0.017$) and the aesthetic gap ($p = 0.0006$) are significant, class alignment is not ($p = 0.80$). In Table~\ref{tab:ood-dog-to-cat-performance-comparison}, noise ($\sigma_{\min} = 0.094$) adds diversity over transport alone ($\sigma_{\min} = 0$).}
\ifreview\par{\color{delcolor}\footnotesize\textsf{[Submission version:]} First, we train the transport map to go from dogs to cats, in the same way we go from corrupted to clean data. The transport map keeps common traits while substituting novel cat-like traits for the exclusively dog-like traits. Second, we train a diffusion model on original cats and the generated dogs-to-cat set with noise injected to avoid propagating transport errors. As seen in Table \ref{tab:ood-dog-to-cat-performance-comparison}, our model gains meaningful diversity over both the filtering and class-conditional baselines while having equivalent class alignment and just slightly smaller aesthetic score \citep{schuhmann2022improvedaesthetic}.}\par\fi

\begin{table}[!htp]\PROV{Rebuttal, reply to uygY, `Missing Error Bars': mean +- std over generation seeds}
    \centering
    \vspace{-0.5em}
    \caption{Performance comparison for the dogs and cats Out-of-Distribution learning experiment. \small{\ADD{Mean $\pm$ standard deviation over generation seeds.}}}
    \label{tab:ood-dog-to-cat-performance-comparison}
    \resizebox{0.75\linewidth}{!}{%
\begin{tabular}{l c c c c}
    \toprule
    \textbf{Method} & $\boldsymbol{\sigma_{\min}}$ & \textbf{Class Alignment} $\uparrow$ & \textbf{Aes. Score} $\uparrow$ & \textbf{Vendi Score} $\uparrow$ \\
    \midrule
    Filtering & $\infty$ & \ADD{$\mathbf{0.9992 \pm 0.0001}$} & \ADD{$4.893 \pm 0.002$} & \ADD{$34.70 \pm 0.06$} \\
    Conditional & \ADD{0.000} & \ADD{$0.9867 \pm 0.0004$} & \ADD{$\mathbf{4.911 \pm 0.002}$} & \ADD{$39.13 \pm 0.03$} \\
    \multirow{4}{*}{\methodname~(Ours)} & 0.000 & \ADD{$0.9953 \pm 0.0002$} & \ADD{$4.812 \pm 0.001$} & \ADD{$40.88 \pm 0.17$} \\
     & 0.094 & \ADD{$0.9912 \pm 0.0001$} & \ADD{$4.805 \pm 0.003$} & \ADD{$\mathbf{41.49 \pm 0.02}$} \\
     & 0.129 & \ADD{$0.9923 \pm 0.0002$} & \ADD{$4.766 \pm 0.001$} & \ADD{$40.70 \pm 0.04$} \\
     & 0.186 & \ADD{$0.9898 \pm 0.0004$} & \ADD{$4.732 \pm 0.002$} & \ADD{$39.08 \pm 0.11$} \\
    \bottomrule
\end{tabular}
}
\ifreview\par\medskip{\color{delcolor}\footnotesize\textsf{[Submission version:]}}\par{\color{delcolor}\footnotesize 
    \centering
    \vspace{-0.5em}
    \textit{Performance comparison for the dogs and cats Out-of-Distribution learning experiment.}
    
    \resizebox{0.75\linewidth}{!}{
    \begin{tabular}{l c c c c}
        \toprule
        \textbf{Method} & $\boldsymbol{\sigma_{\min}}$ & \textbf{Class Alignment} $\uparrow$ & \textbf{Aes. Score} $\uparrow$ & \textbf{Vendi Score} $\uparrow$ \\
        \midrule
        Filtering          & $\infty$ & \textbf{0.9992} & 4.89          & 34.72          \\
        Conditional        & 0.00     & 0.9871          & \textbf{4.91} & 39.16          \\
        \midrule
        \multirow{4}{*}{\methodname~(Ours)} & 0.000 & 0.9953 & 4.81 & 41.07          \\
                                            & 0.094 & 0.9912 & 4.80 & \textbf{41.48} \\
                                            & 0.129 & 0.9925 & 4.77 & 40.65          \\
                                            & 0.186 & 0.9895 & 4.73 & 39.20          \\
    \end{tabular}
    }
}\fi
\end{table}

\begin{table}[!htp]\PROV{Header `DINO FD' renamed `DINOv2 FD' (consistency with the text); numbers unchanged}
    \centering
    \vspace{-1em}
    \caption{Performance comparison for the AestheticImageNet learning experiment.}
    \label{tab:aesthetic-imagenet-performance-comparison}
    \resizebox{\textwidth}{!}{%
\begin{tabular}{l c c c c c c}
    \toprule
    \textbf{Method} & $\boldsymbol{\sigma_{\min}}$ & \ADD{\textbf{DINOv2 FD}} $\downarrow$ & \textbf{Aes. Score} $\uparrow$ & \textbf{Aes. Score $\geq 5.0$} $\uparrow$ & \textbf{Memorization} $\downarrow$ & \textbf{Vendi Score} $\uparrow$ \\
    \midrule
    Baseline & 0.000 & 435 & 4.3443 & 8.39\% & 0.0728 & \textbf{460.68} \\
    Omni & 0.186 & 478 & 4.4195 & 11.04\% & \textbf{0.0624} & 427.63 \\
    \methodname~(Ours) & 0.186 & \textbf{433} & \textbf{4.6411} & \textbf{20.86\%} & 0.1032 & 442.90 \\
    \bottomrule
\end{tabular}
}
\ifreview\par\medskip{\color{delcolor}\footnotesize\textsf{[Submission version:]}}\par{\color{delcolor}\footnotesize 
    \centering
    \vspace{-1em}
    \textit{Performance comparison for the AestheticImageNet learning experiment.}
    
    \resizebox{\textwidth}{!}{
    \begin{tabular}{l c c c c c c}
        \toprule
        \textbf{Method} & $\boldsymbol{\sigma_{\min}}$ & \textbf{DINO FD} $\downarrow$ & \textbf{Aes. Score} $\uparrow$ & \textbf{Aes. Score $\geq 5.0$} $\uparrow$ & \textbf{Memorization} $\downarrow$ & \textbf{Vendi Score} $\uparrow$ \\
        \midrule
        Baseline           & 0.000 & 435            & 4.3443          & 8.39\%           & 0.0728          & \textbf{460.68} \\
        Omni               & 0.186 & 478            & 4.4195          & 11.04\%          & \textbf{0.0624} & 427.63          \\
        \methodname~(Ours) & 0.186 & \textbf{433}   & \textbf{4.6411} & \textbf{20.86\%} & 0.1032          & 442.90          \\
        \bottomrule
    \end{tabular}
    }
}\fi
\end{table}

\subsection{Learning with poor aesthetics data}
\label{sec:experiments_poor_aesthetics}

\begin{figure}[!htp]
    \centering
    \includegraphics[width=\linewidth, height=0.85\textheight, keepaspectratio]{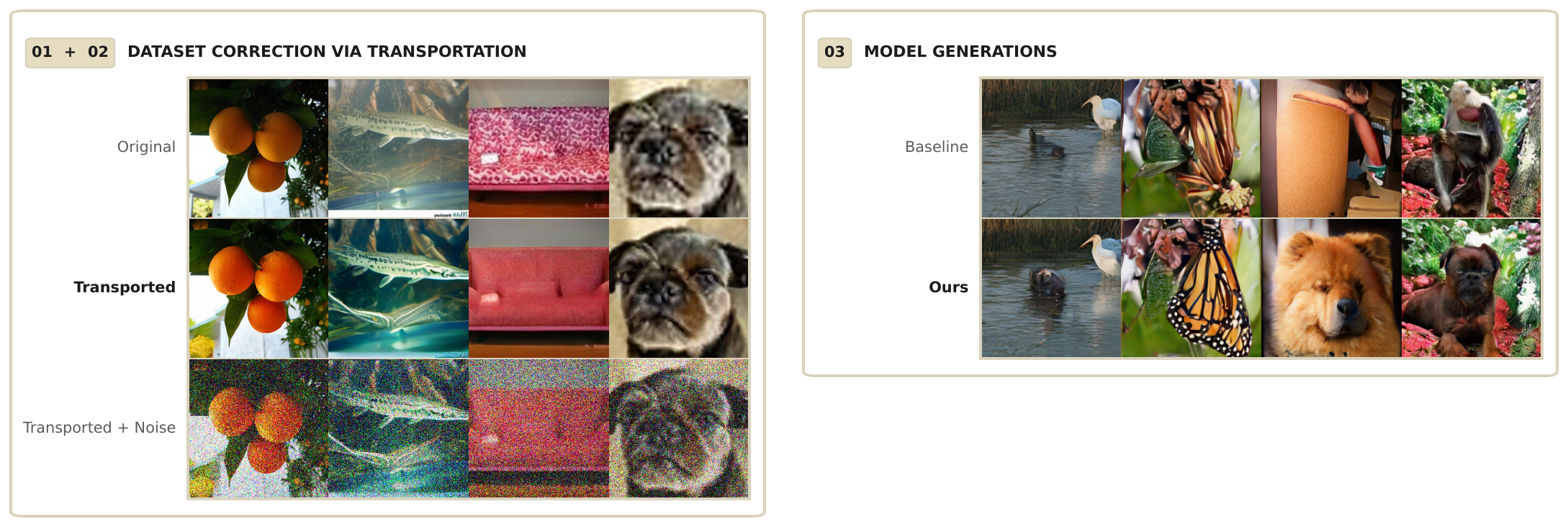}
    \vspace{-1em}
    \caption{Visualization and comparisons of dataset correction (left) and generations by different approaches (right) in the aesthetic ImageNet setting. \small{Transported images (left, row 2) exhibit visible artifacts, which we mask using noise (left, row 3), but are noticeably brighter, less clouded, better looking, and less noisy than the originals (left, row 1). Consequently, our approach obtains better average Aesthetic Score and a higher percentage of high aesthetics images than the models trained on the original ImageNet and with Ambient Omni (adding noise to the low aesthetics part of ImageNet).}}
    \vspace{-0.5em}
    \label{fig:aesthetic-imagenet-visual-comparison}
\end{figure}

In this last experiment, we attempt to improve the aesthetic appearance of ImageNet while remaining faithful to its style. To this end, we split the ImageNet training set into high aesthetics, those with Aesthethic Score $\geq$ 5.0 \citep{schuhmann2022improvedaesthetic}, and low aesthetics, those with Aesthethic Score  $<$ 5.0. Next, we apply our method and first train a transport map from the low-aesthetic set to the high-aesthetic set, followed by noise injection and corruption-aware training \citep{omni} to obtain a generative model. Examples of transported and generated images can be found in Figure \ref{fig:aesthetic-imagenet-visual-comparison}, where we observe how the transport map increases the visual quality of images while largely preserving their identity (left), leading to improved generation (right). Quantitatively, we see in Table \ref{tab:aesthetic-imagenet-performance-comparison} that our method improves average aesthetic score by $0.3$ points, and more than doubles the percentage of high aesthetics ($\geq 5$) generations compared to the baseline. The improvements are a lot higher than with Ambient Omni. \PROV{Rebuttal, reply to pftM, `Table 3 Clarification' (DINOv2 FD mixes quality and diversity; our method overemphasizes higher-quality samples), reworded; the rebuttal promised this clarification in the main text}\ADD{DINOv2 FD barely changes ($435 \to 433$) as it measures quality and diversity jointly: our method trades a little diversity (memorization, Vendi) for quality by overemphasizing high-quality samples during training, while the baseline treats all samples equally.}
\ifreview\par{\color{delcolor}\footnotesize\textsf{[Submission version:]} In this last experiment, we attempt to improve the aesthetic appearance of ImageNet while remaining faithful to its style. To this end, we split the ImageNet training set into high aesthetics, those with Aesthethic Score $\geq$ 5.0 \citep{schuhmann2022improvedaesthetic}, and low aesthetics, those with Aesthethic Score  $<$ 5.0. Next, we apply our method and first train a transport map from the low-aesthetic set to the high-aesthetic set, followed by noise injection and corruption-aware training \citep{omni} to obtain a generative model. Examples of transported and generated images can be found in Figure \ref{fig:aesthetic-imagenet-visual-comparison}, where we observe how the transport map increases the visual quality of images while largely preserving their identity (left), leading to improved generation (right). Quantitatively, we see in Table \ref{tab:aesthetic-imagenet-performance-comparison} that our method improves average aesthetic score by $0.3$ points, and more than doubles the percentage of high aesthetics ($\geq 5$) generations compared to the baseline. The improvements are a lot higher than with Ambient Omni.}\par\fi

\PROV{New section summarizing the rebuttal's transport-map ablations}\ADDBEGIN \subsection{Ablations of the transport stage}
\label{sec:ablations}\ADDEND

\PROV{Rebuttal: reply to pftM, `Different Transport Maps' (LPIPS 0.1073 / 0.2915 / 0.3374 / 0.4011 / 0.4981), reply to oZkX, `Effect of Amount of Clean Data' (0.192 / 0.214), reply to uygY / oZkX, `Additional Corruptions'}\ADDBEGIN We evaluate the transport map by the median LPIPS~\citep{zhang2018unreasonable} of the transported images to their clean versions (Appendix~\ref{sec:appendix:transport-ablations}). For fog, drifting is the best unpaired map (0.2915), ahead of unpaired rectified flow~\citep{liu2022flow} (0.3374) and CycleGAN~\citep{zhu2017unpaired} (0.4011); the foggy inputs score 0.4981, the paired skyline 0.1073. The transport degrades gracefully with less clean data (LPIPS 0.192 with 10\% and 0.214 with 5\% clean data) and also corrects Gaussian noise, a color shift, and a weaker fog.\ADDEND

\vspace{-0.5em}
\section{Conclusion}
\label{sec:conclusion}

\methodname is a principled technique for leveraging abundant low-quality and out-of-distribution data for generative model training. At a time when high-quality sample sources are close to exhausted, our work pushes the frontier of expanding the pool of useful and available data.

\PROV{Camera-ready requirement: funding (Ambient Dataloops text without DSTA, plus the MIT Vision cluster; Giannis Daras's funding) and competing interests, as provided by Adrian}\ADDBEGIN \begin{ack}
This research is supported by a Simons Investigator Award, a Simons Collaboration on Algorithmic Fairness, ONR MURI grants N00014-25-1-2116, N033697-00007, and N00014-26-1-2255, ONR grant N00014-25-1-2296, and support from Ericsson. Giannis Daras is supported by a Jane Street Research Collaboration award, a TPU Research Cloud grant, and compute grants from Lambda Research and Thinking Machines. The experiments were run on the Vista GPU Cluster through the Center for Generative AI (CGAI) and the Texas Advanced Computing Center (TACC) at UT Austin, and on the MIT Vision cluster.

\paragraph{Competing interests.} The authors declare no competing interests.
\end{ack}\ADDEND

\ifreview\begingroup\color{delcolor}\PROV{Empty acknowledgments placeholder of the submission}\begin{ack}
\end{ack}\endgroup\fi

\printbibliography

@article{gelbrich1990formula,
  title={On a formula for the {$L^2$} {W}asserstein metric between measures on {E}uclidean and {H}ilbert spaces},
  author={Gelbrich, Matthias},
  journal={Mathematische Nachrichten},
  volume={147},
  number={1},
  pages={185--203},
  year={1990}
}

@article{brenier1991polar,
  title={Polar factorization and monotone rearrangement of vector-valued functions},
  author={Brenier, Yann},
  journal={Communications on pure and applied mathematics},
  volume={44},
  number={4},
  pages={375--417},
  year={1991},
  publisher={Wiley Online Library}
}

@inproceedings{zhang2018unreasonable,
  title={The unreasonable effectiveness of deep features as a perceptual metric},
  author={Zhang, Richard and Isola, Phillip and Efros, Alexei A and Shechtman, Eli and Wang, Oliver},
  booktitle={Proceedings of the IEEE Conference on Computer Vision and Pattern Recognition},
  pages={586--595},
  year={2018}
}

@misc{heusel2018ganstrainedtimescaleupdate,
      title={GANs Trained by a Two Time-Scale Update Rule Converge to a Local Nash Equilibrium}, 
      author={Martin Heusel and Hubert Ramsauer and Thomas Unterthiner and Bernhard Nessler and Sepp Hochreiter},
      year={2018},
      eprint={1706.08500},
      archivePrefix={arXiv},
      primaryClass={cs.LG},
      url={https://arxiv.org/abs/1706.08500}, 
}

@misc{oquab2024dinov2learningrobustvisual,
      title={DINOv2: Learning Robust Visual Features without Supervision}, 
      author={Maxime Oquab and Timothée Darcet and Théo Moutakanni and Huy Vo and Marc Szafraniec and Vasil Khalidov and Pierre Fernandez and Daniel Haziza and Francisco Massa and Alaaeldin El-Nouby and Mahmoud Assran and Nicolas Ballas and Wojciech Galuba and Russell Howes and Po-Yao Huang and Shang-Wen Li and Ishan Misra and Michael Rabbat and Vasu Sharma and Gabriel Synnaeve and Hu Xu and Hervé Jegou and Julien Mairal and Patrick Labatut and Armand Joulin and Piotr Bojanowski},
      year={2024},
      eprint={2304.07193},
      archivePrefix={arXiv},
      primaryClass={cs.CV},
      url={https://arxiv.org/abs/2304.07193}, 
}

@misc{stein2023exposingflawsgenerativemodel,
      title={Exposing flaws of generative model evaluation metrics and their unfair treatment of diffusion models}, 
      author={George Stein and Jesse C. Cresswell and Rasa Hosseinzadeh and Yi Sui and Brendan Leigh Ross and Valentin Villecroze and Zhaoyan Liu and Anthony L. Caterini and J. Eric T. Taylor and Gabriel Loaiza-Ganem},
      year={2023},
      eprint={2306.04675},
      archivePrefix={arXiv},
      primaryClass={cs.LG},
      url={https://arxiv.org/abs/2306.04675}, 
}

@misc{friedman2023vendiscorediversityevaluation,
      title={The Vendi Score: A Diversity Evaluation Metric for Machine Learning}, 
      author={Dan Friedman and Adji Bousso Dieng},
      year={2023},
      eprint={2210.02410},
      archivePrefix={arXiv},
      primaryClass={cs.LG},
      url={https://arxiv.org/abs/2210.02410}, 
}

@misc{radford2021learningtransferablevisualmodels,
      title={Learning Transferable Visual Models From Natural Language Supervision}, 
      author={Alec Radford and Jong Wook Kim and Chris Hallacy and Aditya Ramesh and Gabriel Goh and Sandhini Agarwal and Girish Sastry and Amanda Askell and Pamela Mishkin and Jack Clark and Gretchen Krueger and Ilya Sutskever},
      year={2021},
      eprint={2103.00020},
      archivePrefix={arXiv},
      primaryClass={cs.CV},
      url={https://arxiv.org/abs/2103.00020}, 
}

@misc{schuhmann2022laion5bopenlargescaledataset,
      title={LAION-5B: An open large-scale dataset for training next generation image-text models}, 
      author={Christoph Schuhmann and Romain Beaumont and Richard Vencu and Cade Gordon and Ross Wightman and Mehdi Cherti and Theo Coombes and Aarush Katta and Clayton Mullis and Mitchell Wortsman and Patrick Schramowski and Srivatsa Kundurthy and Katherine Crowson and Ludwig Schmidt and Robert Kaczmarczyk and Jenia Jitsev},
      year={2022},
      eprint={2210.08402},
      archivePrefix={arXiv},
      primaryClass={cs.CV},
      url={https://arxiv.org/abs/2210.08402}, 
}

@INPROCEEDINGS{imagenet,
  author={Deng, Jia and Dong, Wei and Socher, Richard and Li, Li-Jia and Kai Li and Li Fei-Fei},
  booktitle={2009 IEEE Conference on Computer Vision and Pattern Recognition}, 
  title={ImageNet: A large-scale hierarchical image database}, 
  year={2009},
  volume={},
  number={},
  pages={248-255},
  doi={10.1109/CVPR.2009.5206848}}

@misc{bounoua2025learningmatchunpaireddata,
      title={Learning to Match Unpaired Data with Minimum Entropy Coupling}, 
      author={Mustapha Bounoua and Giulio Franzese and Pietro Michiardi},
      year={2025},
      eprint={2503.08501},
      archivePrefix={arXiv},
      primaryClass={cs.LG},
      url={https://arxiv.org/abs/2503.08501}, 
}

@misc{meanti2025unsupervisedimaginginverseproblems,
      title={Unsupervised Imaging Inverse Problems with Diffusion Distribution Matching}, 
      author={Giacomo Meanti and Thomas Ryckeboer and Michael Arbel and Julien Mairal},
      year={2025},
      eprint={2506.14605},
      archivePrefix={arXiv},
      primaryClass={cs.CV},
      url={https://arxiv.org/abs/2506.14605}, 
}

@misc{karras2022elucidatingdesignspacediffusionbased,
      title={Elucidating the Design Space of Diffusion-Based Generative Models}, 
      author={Tero Karras and Miika Aittala and Timo Aila and Samuli Laine},
      year={2022},
      eprint={2206.00364},
      archivePrefix={arXiv},
      primaryClass={cs.CV},
      url={https://arxiv.org/abs/2206.00364}, 
}

@misc{ho2022classifierfreediffusionguidance,
      title={Classifier-Free Diffusion Guidance}, 
      author={Jonathan Ho and Tim Salimans},
      year={2022},
      eprint={2207.12598},
      archivePrefix={arXiv},
      primaryClass={cs.LG},
      url={https://arxiv.org/abs/2207.12598}, 
}

@misc{schuhmann2022improvedaesthetic,
  author       = {Schuhmann, Christoph},
  title        = {Improved Aesthetic Predictor {[GitHub]}},
  year         = {2022},
  howpublished = {\url{https://github.com/christophschuhmann/improved-aesthetic-predictor}},
}

@misc{karras_analyzing_2024,
	title = {Analyzing and {Improving} the {Training} {Dynamics} of {Diffusion} {Models}},
	url = {http://arxiv.org/abs/2312.02696},
	doi = {10.48550/arXiv.2312.02696},
	urldate = {2026-03-07},
	publisher = {arXiv},
	author = {Karras, Tero and Aittala, Miika and Lehtinen, Jaakko and Hellsten, Janne and Aila, Timo and Laine, Samuli},
	month = mar,
	year = {2024},
	note = {arXiv:2312.02696 [cs]},
}

@misc{deng_generative_2026,
	title = {Generative {Modeling} via {Drifting}},
	copyright = {Creative Commons Attribution 4.0 International},
	url = {https://arxiv.org/abs/2602.04770},
	doi = {10.48550/ARXIV.2602.04770},
	language = {en},
	urldate = {2026-04-15},
	publisher = {arXiv},
	author = {Deng, Mingyang and Li, He and Li, Tianhong and Du, Yilun and He, Kaiming},
	year = {2026},
	note = {Version Number: 2},
}

@inproceedings{ambient_diffusion,
 author = {Daras, Giannis and Shah, Kulin and Dagan, Yuval and Gollakota, Aravind and Dimakis, Alex and Klivans, Adam},
 booktitle = {Advances in Neural Information Processing Systems},
 editor = {A. Oh and T. Naumann and A. Globerson and K. Saenko and M. Hardt and S. Levine},
 pages = {288--313},
 publisher = {Curran Associates, Inc.},
 title = {Ambient Diffusion: Learning Clean Distributions from Corrupted Data},
 url = {https://proceedings.neurips.cc/paper_files/paper/2023/file/012af729c5d14d279581fc8a5db975a1-Paper-Conference.pdf},
 volume = {36},
 year = {2023}
}

@inproceedings{consistent_diffusion_meets_tweedie,
author = {Daras, Giannis and Dimakis, Alexandros G. and Daskalakis, Constantinos},
title = {Consistent diffusion meets tweedie: training exact ambient diffusion models with noisy data},
year = {2024},
publisher = {JMLR.org},
booktitle = {Proceedings of the 41st International Conference on Machine Learning},
articleno = {401},
numpages = {18},
location = {Vienna, Austria},
series = {ICML'24}
}

@inproceedings{
consistent_diffusion,
title={Consistent Diffusion Models: Mitigating Sampling Drift by Learning to be Consistent},
author={Giannis Daras and Yuval Dagan and Alex Dimakis and Constantinos Costis Daskalakis},
booktitle={Thirty-seventh Conference on Neural Information Processing Systems},
year={2023},
url={https://openreview.net/forum?id=GfZGdJHj27}
}

@inproceedings{
gadre2023datacomp,
title={DataComp: In search of the next generation of multimodal datasets},
author={Samir Yitzhak Gadre and Gabriel Ilharco and Alex Fang and Jonathan Hayase and Georgios Smyrnis and Thao Nguyen and Ryan Marten and Mitchell Wortsman and Dhruba Ghosh and Jieyu Zhang and Eyal Orgad and Rahim Entezari and Giannis Daras and Sarah M Pratt and Vivek Ramanujan and Yonatan Bitton and Kalyani Marathe and Stephen Mussmann and Richard Vencu and Mehdi Cherti and Ranjay Krishna and Pang Wei Koh and Olga Saukh and Alexander Ratner and Shuran Song and Hannaneh Hajishirzi and Ali Farhadi and Romain Beaumont and Sewoong Oh and Alex Dimakis and Jenia Jitsev and Yair Carmon and Vaishaal Shankar and Ludwig Schmidt},
booktitle={Thirty-seventh Conference on Neural Information Processing Systems Datasets and Benchmarks Track},
year={2023},
url={https://openreview.net/forum?id=dVaWCDMBof}
}

@inproceedings{
li2024datacomplm,
title={DataComp-{LM}: In search of the next generation of training sets for language models},
author={Jeffrey Li and Alex Fang and Georgios Smyrnis and Maor Ivgi and Matt Jordan and Samir Yitzhak Gadre and Hritik Bansal and Etash Kumar Guha and Sedrick Keh and Kushal Arora and Saurabh Garg and Rui Xin and Niklas Muennighoff and Reinhard Heckel and Jean Mercat and Mayee F Chen and Suchin Gururangan and Mitchell Wortsman and Alon Albalak and Yonatan Bitton and Marianna Nezhurina and Amro Kamal Mohamed Abbas and Cheng-Yu Hsieh and Dhruba Ghosh and Joshua P Gardner and Maciej Kilian and Hanlin Zhang and Rulin Shao and Sarah M Pratt and Sunny Sanyal and Gabriel Ilharco and Giannis Daras and Kalyani Marathe and Aaron Gokaslan and Jieyu Zhang and Khyathi Chandu and Thao Nguyen and Igor Vasiljevic and Sham M. Kakade and Shuran Song and Sujay Sanghavi and Fartash Faghri and Sewoong Oh and Luke Zettlemoyer and Kyle Lo and Alaaeldin El-Nouby and Hadi Pouransari and Alexander T Toshev and Stephanie Wang and Dirk Groeneveld and Luca Soldaini and Pang Wei Koh and Jenia Jitsev and Thomas Kollar and Alex Dimakis and Yair Carmon and Achal Dave and Ludwig Schmidt and Vaishaal Shankar},
booktitle={The Thirty-eight Conference on Neural Information Processing Systems Datasets and Benchmarks Track},
year={2024},
url={https://openreview.net/forum?id=CNWdWn47IE}
}

@article{ambient_proteins,
	author = {Daras, Giannis and Ouyang-Zhang, Jeffrey and Ravishankar, Krithika and Daspit, William and Daskalakis, Costis and Liu, Qiang and Klivans, Adam and Diaz, Daniel J.},
	title = {Ambient Proteins: Training Diffusion Models on Low Quality Structures},
	elocation-id = {2025.07.03.663105},
	year = {2025},
	doi = {10.1101/2025.07.03.663105},
	publisher = {Cold Spring Harbor Laboratory},
	URL = {https://www.biorxiv.org/content/early/2025/07/05/2025.07.03.663105},
	eprint = {https://www.biorxiv.org/content/early/2025/07/05/2025.07.03.663105.full.pdf},
	journal = {bioRxiv}
}

@article{omni,
  title={Ambient Diffusion Omni: Training Good Models with Bad Data},
  author={Daras, Giannis and Rodriguez-Munoz, Adrian and Klivans, Adam and Torralba, Antonio and Daskalakis, Constantinos},
  journal={arXiv preprint arXiv:2506.10038},
  year={2025}

}

@article{
daras2023soft,
title={Soft Diffusion: Score Matching with General Corruptions},
author={Giannis Daras and Mauricio Delbracio and Hossein Talebi and Alex Dimakis and Peyman Milanfar},
journal={Transactions on Machine Learning Research},
issn={2835-8856},
year={2023},
url={https://openreview.net/forum?id=W98rebBxlQ},
note={}
}

@inproceedings{
daras2022multiresolution,
title={Multiresolution Textual Inversion},
author={Giannis Daras and Alex Dimakis},
booktitle={NeurIPS 2022 Workshop on Score-Based Methods},
year={2022},
url={https://openreview.net/forum?id=3JCa_cqKaLy}
}

@inproceedings{
shah2025does,
title={Does Generation Require Memorization? Creative Diffusion Models using Ambient Diffusion},
author={Kulin Shah and Alkis Kalavasis and Adam Klivans and Giannis Daras},
booktitle={Forty-second International Conference on Machine Learning},
year={2025},
url={https://openreview.net/forum?id=GGPM0z3dhU}
}

@inproceedings{
raoof2024infilling,
title={Infilling Score: A Pretraining Data Detection Algorithm for Large Language Models},
author={Negin Raoof and Litu Rout and Giannis Daras and Sujay Sanghavi and Constantine Caramanis and Sanjay Shakkottai and Alex Dimakis},
booktitle={Statistical Foundations of LLMs and Foundation Models (NeurIPS 2024 Workshop)},
year={2024},
url={https://openreview.net/forum?id=YovixNxQRv}
}

@inproceedings{alemohammad2024self,
  title={Self-consuming generative models go mad},
  author={Alemohammad, Sina and Casco-Rodriguez, Josue and Luzi, Lorenzo and Humayun, Ahmed Imtiaz and Babaei, Hossein and LeJeune, Daniel and Siahkoohi, Ali and Baraniuk, Richard G},
  year={2024},
  organization={International Conference on Learning Representations (ICLR)}
}

@article{alemohammad2024selfimproving,
  title={Self-improving diffusion models with synthetic data},
  author={Alemohammad, Sina and Humayun, Ahmed Imtiaz and Agarwal, Shruti and Collomosse, John and Baraniuk, Richard},
  journal={arXiv preprint arXiv:2408.16333},
  year={2024}
}

@article{bai2024expectation,
  title={An expectation-maximization algorithm for training clean diffusion models from corrupted observations},
  author={Bai, Weimin and Wang, Yifei and Chen, Wenzheng and Sun, He},
  journal={Advances in Neural Information Processing Systems},
  volume={37},
  pages={19447--19471},
  year={2024}
}

@inproceedings{ddpm,
author = {Ho, Jonathan and Jain, Ajay and Abbeel, Pieter},
title = {Denoising diffusion probabilistic models},
year = {2020},
isbn = {9781713829546},
publisher = {Curran Associates Inc.},
address = {Red Hook, NY, USA},
booktitle = {Proceedings of the 34th International Conference on Neural Information Processing Systems},
articleno = {574},
numpages = {12},
location = {Vancouver, BC, Canada},
series = {NIPS '20}
}

@inproceedings{ncsn,
  title={Generative Modeling by Estimating Gradients of the Data Distribution},
  author={Song, Yang and Ermon, Stefano},
  booktitle={Advances in Neural Information Processing Systems},
  pages={11895--11907},
  year={2019}
}

@inproceedings{
  sde_diffusion,
  title={Score-Based Generative Modeling through Stochastic Differential Equations},
  author={Yang Song and Jascha Sohl-Dickstein and Diederik P Kingma and Abhishek Kumar and Stefano Ermon and Ben Poole},
  booktitle={International Conference on Learning Representations},
  year={2021},
  url={https://openreview.net/forum?id=PxTIG12RRHS}
}

@inproceedings{somepalli2023diffusion,
  title={Diffusion art or digital forgery? investigating data replication in diffusion models},
  author={Somepalli, Gowthami and Singla, Vasu and Goldblum, Micah and Geiping, Jonas and Goldstein, Tom},
  booktitle={Proceedings of the IEEE/CVF conference on computer vision and pattern recognition},
  pages={6048--6058},
  year={2023}
}

@inproceedings{
somepalli2023understanding,
title={Understanding and Mitigating Copying in Diffusion Models},
author={Gowthami Somepalli and Vasu Singla and Micah Goldblum and Jonas Geiping and Tom Goldstein},
booktitle={Thirty-seventh Conference on Neural Information Processing Systems},
year={2023},
url={https://openreview.net/forum?id=HtMXRGbUMt}
}

@article{lukoianov2025locality,
  title={Locality in Image Diffusion Models Emerges from Data Statistics},
  author={Lukoianov, Artem and Yuan, Chenyang and Solomon, Justin and Sitzmann, Vincent},
  journal={arXiv preprint arXiv:2509.09672},
  year={2025}
}

@inproceedings{
kamb2025an,
title={An analytic theory of creativity in convolutional diffusion models},
author={Mason Kamb and Surya Ganguli},
booktitle={Forty-second International Conference on Machine Learning},
year={2025},
url={https://openreview.net/forum?id=ilpL2qACla}
}

@inproceedings{
kadkhodaie2024generalization,
title={Generalization in diffusion models arises from geometry-adaptive harmonic representations},
author={Zahra Kadkhodaie and Florentin Guth and Eero P Simoncelli and St{\'e}phane Mallat},
booktitle={The Twelfth International Conference on Learning Representations},
year={2024},
url={https://openreview.net/forum?id=ANvmVS2Yr0}
}

@inproceedings{
bora2018ambientgan,
title={Ambient{GAN}: Generative models from lossy measurements},
author={Ashish Bora and Eric Price and Alexandros G. Dimakis},
booktitle={International Conference on Learning Representations},
year={2018},
url={https://openreview.net/forum?id=Hy7fDog0b},
}

@inproceedings{
sfbd,
title={Stochastic Forward--Backward Deconvolution: Training Diffusion Models with Finite Noisy Datasets},
author={Haoye Lu and Qifan Wu and Yaoliang Yu},
booktitle={Forty-second International Conference on Machine Learning},
year={2025},
url={https://openreview.net/forum?id=WrWqv3mpQx}
}

@inproceedings{
rozet2024learning,
title={Learning Diffusion Priors from Observations by Expectation Maximization},
author={Fran{\c{c}}ois Rozet and G{\'e}r{\^o}me Andry and Francois Lanusse and Gilles Louppe},
booktitle={The Thirty-eighth Annual Conference on Neural Information Processing Systems},
year={2024},
url={https://openreview.net/forum?id=7v88Fh6iSM}
}

@inproceedings{
padmakumar2024does,
title={Does Writing with Language Models Reduce Content Diversity?},
author={Vishakh Padmakumar and He He},
booktitle={The Twelfth International Conference on Learning Representations},
year={2024},
url={https://openreview.net/forum?id=Feiz5HtCD0}
}

@book{oksendal2013stochastic,
  title={Stochastic differential equations: an introduction with applications},
  author={Oksendal, Bernt},
  year={2013},
  publisher={Springer Science \& Business Media}
}

@article{kaplan2020scaling,
  title={Scaling laws for neural language models},
  author={Kaplan, Jared and McCandlish, Sam and Henighan, Tom and Brown, Tom B and Chess, Benjamin and Child, Rewon and Gray, Scott and Radford, Alec and Wu, Jeffrey and Amodei, Dario},
  journal={arXiv preprint arXiv:2001.08361},
  year={2020}
}

@article{henighan2020scaling,
  title={Scaling laws for autoregressive generative modeling},
  author={Henighan, Tom and Kaplan, Jared and Katz, Mor and Chen, Mark and Hesse, Christopher and Jackson, Jacob and Jun, Heewoo and Brown, Tom B and Dhariwal, Prafulla and Gray, Scott and others},
  journal={arXiv preprint arXiv:2010.14701},
  year={2020}
}

@article{black2023training,
  title={Training diffusion models with reinforcement learning},
  author={Black, Kevin and Janner, Michael and Du, Yilun and Kostrikov, Ilya and Levine, Sergey},
  journal={arXiv preprint arXiv:2305.13301},
  year={2023}
}

@article{salimans2022progressive,
  title={Progressive distillation for fast sampling of diffusion models},
  author={Salimans, Tim and Ho, Jonathan},
  journal={arXiv preprint arXiv:2202.00512},
  year={2022}
}

@inproceedings{running_out_of_data,
author = {Villalobos, Pablo and Ho, Anson and Sevilla, Jaime and Besiroglu, Tamay and Heim, Lennart and Hobbhahn, Marius},
title = {Position: will we run out of data? limits of LLM scaling based on human-generated data},
year = {2024},
publisher = {JMLR.org},
booktitle = {Proceedings of the 41st International Conference on Machine Learning},
articleno = {2024},
numpages = {22},
location = {Vienna, Austria},
series = {ICML'24}
}

@inproceedings{chinchilla,
author = {Hoffmann, Jordan and Borgeaud, Sebastian and Mensch, Arthur and Buchatskaya, Elena and Cai, Trevor and Rutherford, Eliza and de Las Casas, Diego and Hendricks, Lisa Anne and Welbl, Johannes and Clark, Aidan and Hennigan, Tom and Noland, Eric and Millican, Katie and van den Driessche, George and Damoc, Bogdan and Guy, Aurelia and Osindero, Simon and Simonyan, Karen and Elsen, Erich and Vinyals, Oriol and Rae, Jack W. and Sifre, Laurent},
title = {Training compute-optimal large language models},
year = {2022},
isbn = {9781713871088},
publisher = {Curran Associates Inc.},
address = {Red Hook, NY, USA},
booktitle = {Proceedings of the 36th International Conference on Neural Information Processing Systems},
articleno = {2176},
numpages = {15},
location = {New Orleans, LA, USA},
series = {NIPS '22}
}

@article{dataloops,
  title={Ambient Dataloops: Generative Models for Dataset Refinement},
  author={Rodr{\'i}guez-Mu{\~n}oz, Adri{\'a}n and Daspit, William and Klivans, Adam and Torralba, Antonio and Daskalakis, Constantinos and Daras, Giannis},
  journal={arXiv preprint arXiv:2601.15417},
  year={2026}
}

@article{hosseintabar2025diffem,
  title={Diffem: Learning from corrupted data with diffusion models via expectation maximization},
  author={Hosseintabar, Danial and Chen, Fan and Daras, Giannis and Torralba, Antonio and Daskalakis, Constantinos},
  journal={arXiv preprint arXiv:2510.12691},
  year={2025}
}

@article{sfbdomni,
  title={SFBD-OMNI: Bridge models for lossy measurement restoration with limited clean samples},
  author={Lu, Haoye and Yu, Yaoliang and Ho, Darren},
  journal={arXiv preprint arXiv:2512.17051},
  year={2025}
}

@article{park2025measurement,
  title={Measurement score-based diffusion model},
  author={Park, Chicago Y and Shoushtari, Shirin and An, Hongyu and Kamilov, Ulugbek S},
  journal={arXiv preprint arXiv:2505.11853},
  year={2025}
}

@article{modi2025generative,
  title={Generative Modeling from Black-box Corruptions via Self-Consistent Stochastic Interpolants},
  author={Modi, Chirag and Han, Jiequn and Vanden-Eijnden, Eric and Bruna, Joan},
  journal={arXiv preprint arXiv:2512.10857},
  year={2025}
}

@article{kawar2023gsure,
  title={Gsure-based diffusion model training with corrupted data},
  author={Kawar, Bahjat and Elata, Noam and Michaeli, Tomer and Elad, Michael},
  journal={arXiv preprint arXiv:2305.13128},
  year={2023}
}

@inproceedings{aali2023solving,
  title={Solving inverse problems with score-based generative priors learned from noisy data},
  author={Aali, Asad and Arvinte, Marius and Kumar, Sidharth and Tamir, Jonathan I},
  booktitle={2023 57th Asilomar Conference on Signals, Systems, and Computers},
  pages={837--843},
  year={2023},
  organization={IEEE}
}

@article{dai2023emu,
  title={Emu: Enhancing image generation models using photogenic needles in a haystack},
  author={Dai, Xiaoliang and Hou, Ji and Ma, Chih-Yao and Tsai, Sam and Wang, Jialiang and Wang, Rui and Zhang, Peizhao and Vandenhende, Simon and Wang, Xiaofang and Dubey, Abhimanyu and others},
  journal={arXiv preprint arXiv:2309.15807},
  year={2023}
}

@inproceedings{sd3,
  title={Scaling rectified flow transformers for high-resolution image synthesis},
  author={Esser, Patrick and Kulal, Sumith and Blattmann, Andreas and Entezari, Rahim and M{\"u}ller, Jonas and Saini, Harry and Levi, Yam and Lorenz, Dominik and Sauer, Axel and Boesel, Frederic and others},
  booktitle={Forty-first international conference on machine learning},
  year={2024}
}

@article{podell2023sdxl,
  title={Sdxl: Improving latent diffusion models for high-resolution image synthesis},
  author={Podell, Dustin and English, Zion and Lacey, Kyle and Blattmann, Andreas and Dockhorn, Tim and M{\"u}ller, Jonas and Penna, Joe and Rombach, Robin},
  journal={arXiv preprint arXiv:2307.01952},
  year={2023}
}

@article{laion400m,
  title={Laion-400m: Open dataset of clip-filtered 400 million image-text pairs},
  author={Schuhmann, Christoph and Vencu, Richard and Beaumont, Romain and Kaczmarczyk, Robert and Mullis, Clayton and Katta, Aarush and Coombes, Theo and Jitsev, Jenia and Komatsuzaki, Aran},
  journal={arXiv preprint arXiv:2111.02114},
  year={2021}
}

@article{chen2023pixart,
  title={Pixart-a: Fast training of diffusion transformer for photorealistic text-to-image synthesis},
  author={Chen, Junsong and Yu, Jincheng and Ge, Chongjian and Yao, Lewei and Xie, Enze and Wu, Yue and Wang, Zhongdao and Kwok, James and Luo, Ping and Lu, Huchuan and others},
  journal={arXiv preprint arXiv:2310.00426},
  year={2023}
}

@inproceedings{zheng2024any,
  title={Any-size-diffusion: Toward efficient text-driven synthesis for any-size hd images},
  author={Zheng, Qingping and Guo, Yuanfan and Deng, Jiankang and Han, Jianhua and Li, Ying and Xu, Songcen and Xu, Hang},
  booktitle={Proceedings of the AAAI Conference on Artificial Intelligence},
  volume={38},
  number={7},
  pages={7571--7578},
  year={2024}
}

@inproceedings{rombach2022high,
  title={High-resolution image synthesis with latent diffusion models},
  author={Rombach, Robin and Blattmann, Andreas and Lorenz, Dominik and Esser, Patrick and Ommer, Bj{\"o}rn},
  booktitle={Proceedings of the IEEE/CVF conference on computer vision and pattern recognition},
  pages={10684--10695},
  year={2022}
}

@article{matsuzaki2026score,
  title={SCoRe: Clean Image Generation from Diffusion Models Trained on Noisy Images},
  author={Matsuzaki, Yuta and Uchida, Seiichi and Takezaki, Shumpei},
  journal={arXiv preprint arXiv:2604.09436},
  year={2026}
}

@article{chen2022sampling,
  title={Sampling is as easy as learning the score: theory for diffusion models with minimal data assumptions},
  author={Chen, Sitan and Chewi, Sinho and Li, Jerry and Li, Yuanzhi and Salim, Adil and Zhang, Anru R},
  journal={arXiv preprint arXiv:2209.11215},
  year={2022}
}

@inproceedings{afhq,
  title={Stargan v2: Diverse image synthesis for multiple domains},
  author={Choi, Yunjey and Uh, Youngjung and Yoo, Jaejun and Ha, Jung-Woo},
  booktitle={Proceedings of the IEEE/CVF conference on computer vision and pattern recognition},
  pages={8188--8197},
  year={2020}
}

@article{liu2022flow,
  title={Flow straight and fast: Learning to generate and transfer data with rectified flow},
  author={Liu, Xingchao and Gong, Chengyue and Liu, Qiang},
  journal={arXiv preprint arXiv:2209.03003},
  year={2022}
}

@article{lipman2022flow,
  title={Flow matching for generative modeling},
  author={Lipman, Yaron and Chen, Ricky TQ and Ben-Hamu, Heli and Nickel, Maximilian and Le, Matt},
  journal={arXiv preprint arXiv:2210.02747},
  year={2022}
}

@inproceedings{zhu2017unpaired,
  title={Unpaired image-to-image translation using cycle-consistent adversarial networks},
  author={Zhu, Jun-Yan and Park, Taesung and Isola, Phillip and Efros, Alexei A},
  booktitle={Proceedings of the IEEE international conference on computer vision},
  pages={2223--2232},
  year={2017}
}

@article{kim2023unpaired,
  title={Unpaired image-to-image translation via neural schr$\backslash$" odinger bridge},
  author={Kim, Beomsu and Kwon, Gihyun and Kim, Kwanyoung and Ye, Jong Chul},
  journal={arXiv preprint arXiv:2305.15086},
  year={2023}
}

@article{liu20232,
  title={I$^2$SB: Image-to-Image Schr{\"o}dinger Bridge},
  author={Liu, Guan-Horng and Vahdat, Arash and Huang, De-An and Theodorou, Evangelos A and Nie, Weili and Anandkumar, Anima},
  journal={arXiv preprint arXiv:2302.05872},
  year={2023}
}

@inproceedings{cyclediffusion,
  title={A latent space of stochastic diffusion models for zero-shot image editing and guidance},
  author={Wu, Chen Henry and De la Torre, Fernando},
  booktitle={Proceedings of the IEEE/CVF International Conference on Computer Vision},
  pages={7378--7387},
  year={2023}
}

@article{wang2023scientific,
  title={Scientific discovery in the age of artificial intelligence},
  author={Wang, Hanchen and Fu, Tianfan and Du, Yuanqi and Gao, Wenhao and Huang, Kexin and Liu, Ziming and Chandak, Payal and Liu, Shengchao and Van Katwyk, Peter and Deac, Andreea and others},
  journal={Nature},
  volume={620},
  number={7972},
  pages={47--60},
  year={2023},
  publisher={Nature Publishing Group UK London}
}

@book{torralba2024foundations,
  title={Foundations of computer vision},
  author={Torralba, Antonio and Isola, Phillip and Freeman, William T},
  year={2024},
  publisher={MIT Press}
}

@article{field1987relations,
  title={Relations between the statistics of natural images and the response properties of cortical cells},
  author={Field, David J},
  journal={Journal of the Optical Society of America A},
  volume={4},
  number={12},
  pages={2379--2394},
  year={1987},
  publisher={Optical Society of America}
}

@misc{dieleman2024spectral,
  author = {Dieleman, Sander},
  title = {Diffusion is spectral autoregression},
  url = {https://sander.ai/2024/09/02/spectral-autoregression.html},
  year = {2024}
}

@article{hu2022lora,
  title={Lora: Low-rank adaptation of large language models.},
  author={Hu, Edward J and Shen, Yelong and Wallis, Phillip and Allen-Zhu, Zeyuan and Li, Yuanzhi and Wang, Shean and Wang, Liang and Chen, Weizhu and others},
  journal={Iclr},
  volume={1},
  number={2},
  pages={3},
  year={2022}
}

@inproceedings{ruiz2023dreambooth,
  title={Dreambooth: Fine tuning text-to-image diffusion models for subject-driven generation},
  author={Ruiz, Nataniel and Li, Yuanzhen and Jampani, Varun and Pritch, Yael and Rubinstein, Michael and Aberman, Kfir},
  booktitle={Proceedings of the IEEE/CVF conference on computer vision and pattern recognition},
  pages={22500--22510},
  year={2023}
}

@article{gal2022image,
  title={An image is worth one word: Personalizing text-to-image generation using textual inversion},
  author={Gal, Rinon and Alaluf, Yuval and Atzmon, Yuval and Patashnik, Or and Bermano, Amit H and Chechik, Gal and Cohen-Or, Daniel},
  journal={arXiv preprint arXiv:2208.01618},
  year={2022}
}

@article{classifier_guidance,
  title={Diffusion models beat gans on image synthesis},
  author={Dhariwal, Prafulla and Nichol, Alexander},
  journal={Advances in neural information processing systems},
  volume={34},
  pages={8780--8794},
  year={2021}
}

@inproceedings{zhang2024large,
  title={Large-scale reinforcement learning for diffusion models},
  author={Zhang, Yinan and Tzeng, Eric and Du, Yilun and Kislyuk, Dmitry},
  booktitle={European Conference on Computer Vision},
  pages={1--17},
  year={2024},
  organization={Springer}
}

\PROV{LaTeX layout only (\textbackslash\{\}raggedbottom in the appendix)}\newpage
\appendix
\raggedbottom %
\addtocontents{toc}{\protect\setcounter{tocdepth}{2}}

\begin{center}
  \LARGE \textbf{Table of Contents: Appendix}
\end{center}
\tableofcontents
\vspace{2em}

\section{Theoretical Analysis}
\label{app:simple}

\subsection{Omitted Proofs from Section~\ref{sec:theory}}
\label{app:simple-setup}

\begin{proof}[Proof of Theorem~\ref{thm:simple-alignment}]
By the parallelogram identity applied to $a = x - \Phi(x)$, $b = T(x) - \Phi(x)$,
\begin{align}
\big\|(1-s)\,x + s\,T(x) - \Phi(x)\big\|^2 \;=\; (1-s)\,&\|x - \Phi(x)\|^2 \; \notag\\&+\; s\,\|T(x) - \Phi(x)\|^2 \;-\; s(1-s)\,\|x - T(x)\|^2. \label{eq:parallelogram}
\end{align}
The expectations of the first and last terms on the RHS of the above with respect to $x ~\sim q_0$ are, respectively, $(1-s)\,W_2^2(q_0, p_0)$ and $-s(1-s)\,W_2^2(q_0, \hat p_0)$, because $\Phi$ and $T$ are Brenier maps. To handle the middle term, expand $\|T(x) - \Phi(x)\|^2 = \|T(x) - x\|^2 + 2\langle T(x) - x,\, x - \Phi(x)\rangle + \|x - \Phi(x)\|^2$, whose expectation with respect to $x\sim q_0$ is $W_2^2(q_0, \hat p_0) + 2\beta + W_2^2(q_0, p_0)$. All in all, the expectation of~\eqref{eq:parallelogram} with respect to $x\sim q_0$ is:
$$W_2^2(q_0, p_0) + s^2W_2^2(q_0, \hat p_0) + 2\beta s.$$
On the other hand, for $x \sim q_0$, the pair $((1-s)x+sT(x),\Phi(x))$ is a valid coupling of $\rho^\star_s$ and $p_0$. Therefore, the expectation of the LHS of~\eqref{eq:parallelogram} with respect to $x \sim q_0$ provides an upper bound to $W_2^2(\rho^\star_s, p_0)$. Putting the above together yields~\eqref{eq:simple-ddagger}.
\end{proof}
\begin{proof}[Proof of Corollary~\ref{cor:better than q0}]
From Theorem \ref{thm:simple-alignment}, we have the upper bound:
$$W_2^2\big(\rho^\star_s,\, p_0\big) - W_2^2(q_0,\, p_0) \;\le\; s^2 W_2^2\big(q_0,\, \hat p_0 \big) + 2s\beta$$
The first claim of the corollary is clear. If $\cos \theta >0$, then $\beta <0$ hence for small enough $s$ the negative linear term on the right-hand side of the above overtakes the positive quadratic term.

Now let us move to the second claim. By definition, we substitute $\beta = -\cos\theta \cdot W_2(q_0, p_0) \cdot W_2(q_0, \hat p_0)$ into the inequality:
$$W_2^2\big(\rho^\star_s,\, p_0\big) - W_2^2(q_0,\, p_0) \;\le\; s^2 W_2^2(q_0, \hat p_0) - 2s \cos\theta W_2(q_0, p_0) W_2(q_0, \hat p_0).$$

We want to show that $W_2(\rho^\star_s, p_0) < W_2(q_0, p_0)$ for all $s \in (0, 1)$, which occurs if the right-hand side is strictly negative:
$$s^2 W_2^2(q_0, \hat p_0) - 2s \cos\theta W_2(q_0, p_0) W_2(q_0, \hat p_0) < 0$$

Since $s > 0$ and assuming $W_2(q_0, p_0) > 0$, we have:
$$\cos\theta > \frac{s}{2} \frac{W_2(q_0, \hat p_0)}{W_2(q_0, p_0)}$$

Because this must hold for all $s \in (0, 1)$, it is sufficient for the inequality to hold at the strict upper limit $s = 1$. Thus, if
$$\cos\theta > \frac{1}{2} \frac{W_2(q_0, \hat p_0)}{W_2(q_0, p_0)}$$
then the right-hand side is negative, and $W_2(\rho^\star_s, p_0) < W_2(q_0, p_0)$ for all $s \in (0, 1)$.
\end{proof}

\vspace{1em}

\begin{proof}[Proof of Corollary~\ref{cor:simple-alignment}]
We define the upper bound of the distance difference as a function of the step size $s$:
$$f(s) = s^2 W_2^2(q_0, \hat p_0) - 2s \cos\theta W_2(q_0, p_0) W_2(q_0, \hat p_0).$$

This is a convex quadratic in $s$. The unconstrained minimizing $s^*$ is

$$s^* = \cos\theta \frac{W_2(q_0, p_0)}{W_2(q_0, \hat p_0)}.$$

For $s^*$ to be strictly within the interpolation interval $(0, 1)$ without overshooting, we require $s^* < 1$, which gives the necessary upper bound condition on $\cos\theta$:
$$\cos\theta < \frac{W_2(q_0, \hat p_0)}{W_2(q_0, p_0)}$$

Next, evaluating the quadratic $f(s)$ at $s = s^*$ gives the minimum value it can take, which gives the smallest possible $W_2^2\big(\rho^\star_{s^*},\, p_0\big)$ as follows:
$$W_2^2\big(\rho^\star_{s^*},\, p_0\big) - W_2^2(q_0,\, p_0) \;\le\; (s^*)^2 W_2^2(q_0, \hat p_0) - 2s^* \cos\theta W_2(q_0, p_0) W_2(q_0, \hat p_0)$$

Substituting $s^*$ back into this expression simplifies to:
$$W_2^2\big(\rho^\star_{s^*},\, p_0\big) - W_2^2(q_0,\, p_0) \;\le\; -\cos^2\theta W_2^2(q_0, p_0)$$

Rearranging this, the best-case squared distance is bounded by:
$$W_2^2\big(\rho^\star_{s^*},\, p_0\big) \;\le\; W_2^2(q_0, p_0) - \cos^2\theta W_2^2(q_0, p_0)$$

We require this optimally transported distance to be strictly less than  $W_2^2(\hat p_0, p_0)$:
$$W_2^2(q_0, p_0) - \cos^2\theta W_2^2(q_0, p_0) < W_2^2(\hat p_0, p_0)$$

Rearranging to solve for $\cos\theta$:
$$\cos\theta > \frac{\sqrt{W_2^2(q_0, p_0) - W_2^2(\hat p_0, p_0)}}{W_2(q_0, p_0)}$$

Combining the lower bound (alignment requirement) and upper bound (no overshooting requirement) yields the stated condition, ensuring there exists an $s^* \in (0, 1)$ such that $W_2(\rho^\star_{s^*}, p_0) < W_2(\hat p_0, p_0)$.
\end{proof}

\PROV{Rebuttal, reply to pftM, `Bounding FID Instead of Wasserstein Distance': FID = W between fitted Gaussians <= W between embeddings (Gelbrich) <= L W (Lipschitz), written out as a lemma}\ADDBEGIN \subsection{From \texorpdfstring{$W_2$}{W2} Bounds to FID and DINOv2 FD}
\label{app:fid}\ADDEND

\PROV{Rebuttal, reply to pftM, `Bounding FID Instead of Wasserstein Distance': FID = W between fitted Gaussians <= W between embeddings (Gelbrich) <= L W (Lipschitz), written out as a lemma}\ADDBEGIN For a distribution $\mu$ on $\mathbb R^k$ with finite second moments, let $\mathcal N(\mu)$ be the Gaussian with the same mean and covariance. For a feature map $\phi:\mathbb R^d \to \mathbb R^k$ and $p, q \in \mathcal P_2(\mathbb R^d)$, the Fr\'echet distance of Appendix~\ref{sec:appendix:metrics} is
$$\mathrm{FD}_\phi(p, q) = W_2^2\big(\mathcal N(\phi_\# p),\, \mathcal N(\phi_\# q)\big) = \|m_p - m_q\|^2 + \mathrm{Tr}\big(\Sigma_p + \Sigma_q - 2\,(\Sigma_p \Sigma_q)^{1/2}\big),$$
where $m_p, \Sigma_p$ and $m_q, \Sigma_q$ are the means and covariances of $\phi_\# p$ and $\phi_\# q$. FID uses the Inception-v3 features and DINOv2 FD the DINOv2 features.\ADDEND

\PROV{Rebuttal, reply to pftM, `Bounding FID Instead of Wasserstein Distance': FID = W between fitted Gaussians <= W between embeddings (Gelbrich) <= L W (Lipschitz), written out as a lemma}\ADDBEGIN \begin{lemma}
\label{lem:fid}
Let $p, q \in \mathcal P_2(\mathbb R^d)$ and let $\phi: \mathbb R^d \to \mathbb R^k$ be $L$-Lipschitz. Then
$$\mathrm{FD}_\phi(p, q) \;\le\; W_2^2(\phi_\# p, \phi_\# q) \;\le\; L^2\, W_2^2(p, q).$$
\end{lemma}\ADDEND

\PROV{Rebuttal, reply to pftM, `Bounding FID Instead of Wasserstein Distance': FID = W between fitted Gaussians <= W between embeddings (Gelbrich) <= L W (Lipschitz), written out as a lemma}\ADDBEGIN The first inequality is Gelbrich's bound~\citep{gelbrich1990formula}, and the second follows from the Lipschitz assumption. Combined with Theorem~\ref{thm:simple-alignment}, this yields the desired upper bound.\ADDEND

\section{Additional Background and Related Work}
\label{appendix_sec_background}
\subsection{Latent Space Diffusion}

For high-dimensional distributions $p_0$, training a diffusion model is a computationally intensive process as both the input and the output of the network to be trained live in this high-dimensional space. In the seminal work of~\citep{rombach2022high}, the authors circumvent this issue by performing the diffusion in a latent space. In particular, the authors first train an encoder function $\mathrm{Enc}: \mathbb R^d \to \mathbb R^k$ and a decoder function $\mathrm{Dec}: \mathbb R^k \to \mathbb R^d$ that try to achieve lossless compression, i.e. these networks are trained such that:
$$
\mathrm{Dec}\left( \mathrm{Enc}\left(X_0 \right) \right) \approx X_0, \quad X_0 \sim p_0
$$
while the dimension $k$ remains small compared to $d$.

Given those functions, we can now train the diffusion model to target the lower-dimensional distribution induced by the encoder, i.e. we want to learn to sample random variables $Z_0 = \mathrm{Enc}(X_0), \quad X_0 \sim p_0$, since the decoder can map back the latents to the original space. The diffusion process in this latent space can be trained more efficiently because of the reduced dimensionality. In practice, the latent space for the diffusion modeling is obtained by training a Variational AutoEncoder (VAE). The VAE can be trained offline or jointly with the diffusion model. 

\subsection{Variational Autoencoders}
To establish some notation, we use $\omega$ for the parameters of the encoder and $\phi$ for the parameters of the decoder. The encoder is typically chosen to be a stochastic function, parametrized as $\mathrm{Enc}_{\omega}(X_0) \sim \mathcal N(\mu_{\omega}(X_0), \sigma_{\omega}(X_0))$. We further write:

$$
Z_0 = \mathrm{Enc}_{\omega}(X_0), \quad \bar Z_0 = \mu_{\omega}(X_0), \quad \hat X_0 = \mathrm{Dec}_{\phi}(Z_0), \quad \bar {X_0} = \mathrm{Dec}_{\phi}(\bar Z_0).
$$

The VAE is typically trained by minimizing the following objective:

\PROV{LaTeX layout only (equation split over two lines; it overflowed the margin)}\ADD{\begin{equation*}
\begin{aligned}
J(\phi, \omega) = \mathbb E_{X_0, Z_0, \hat X_0}\Big[ &\underbrace{\| \hat X_0 - X_0 \|_1 + \mathrm{LPIPS}(\hat X_0, X_0)}_{\mathrm{reconstruction \ losses}} \\
&+ \mathrm{d}_{\mathrm{KL}}\big( \mathcal N(\mu_{\omega}(X_0), \sigma_{\omega}(X_0)), \mathcal N(0, I_d) \big)\Big].
\end{aligned}
\end{equation*}}
\ifreview\par{\color{delcolor}\footnotesize\textsf{[Submission version:]} $$
J(\phi, \omega) = \mathbb E_{X_0, Z_0, \hat X_0}\left[ \underbrace{\left|\left| \hat X_0 - X_0 \right|\right|_1 + \mathrm{LPIPS}(\hat X_0, X_0)}_{\mathrm{reconstruction \ losses}} + \mathrm{d}_{\mathrm{KL}}\left( \mathcal N(\mu_{\omega}(X_0), \sigma_{\omega}(X_0)), \mathcal N(0, I_d) \right)\right].
$$}\par\fi

In certain implementations, the VAE also has an additional adversarial loss where a discriminator is trained to distinguish between $\hat X_0$ and $X_0$. For the ease of presentation, we skip this adversarial loss for now.

\PROV{Submission Sec. 3.3 paragraph moved here verbatim (page budget) + rebuttal, reply to oZkX: overfitting only at extreme clean-data scarcity}\ADDBEGIN \subsection{Controlling Overfitting to \texorpdfstring{$\hat p_0$}{the Empirical Distribution}}
\label{sec:appendix:overfitting}
An important risk in our approach is that when we fit the transport map with limited samples from $p_0$, we can overfit to the empirical distribution $\hat p_0$ and not make meaningful progress towards the underlying continuous density. Indeed, generative models have been shown to memorize their training sets, especially when the sample size is small~\citep{somepalli2023diffusion, somepalli2023understanding, kadkhodaie2024generalization, shah2025does, kamb2025an, lukoianov2025locality, raoof2024infilling}. Our theoretical analysis controls this overfitting behavior via the $s$ parameter in the regularized optimal transport problem of Eq. \eqref{eq:simple-reg-ot}. In practice, we find that conditional models (like the ones we fit) collapse much less to the target distribution than their unconditional counterparts: we only observed overfitting to $\hat p_0$ when clean data was extremely scarce. We also note that while fully controlling the overfitting to the empirical as our theory requests is impossible, there are some practical ways to mitigate it by selecting appropriate model sizes, early stopping the training, or by augmenting the training set. That said, we did not find the need for such extensive regularizations. We provide all of our experimental parameters in Appendix Section \ref{sec:appendix:training-details}.\ADDEND

\PROV{Submission text moved here (page budget)}\subsection{Natural \ADD{Baselines}}
\label{sec:appendix:natural-baselines}
Despite the lack of theoretical guarantees, several empirical ideas have shown promise in the space of leveraging imperfect samples during the training of a diffusion model. We briefly list some below.
\ifreview\par{\color{delcolor}\footnotesize\textsf{[Submission version:]} \textbf{Natural baselines}
Despite the lack of theoretical guarantees, several empirical ideas have shown promise in the space of leveraging imperfect samples during the training of a diffusion model. We briefly list some below.}\par\fi

\PROV{Submission text moved here (page budget)}\begin{itemize}
    \item \textbf{High-quality fine-tuning~\citep{dai2023emu, podell2023sdxl, sd3}}. A standard heuristic technique is to use all the data during the pre-training and then perform a finetuning stage in the in-distribution / high-quality set. Longer finetuning typically increases the quality of the generated samples at the cost of diversity. Practitioners control this trade-off by carefully tuning the finetuning duration or by constraining the number of parameters that can be changed in the finetuning stage~\citep{hu2022lora, gal2022image, daras2022multiresolution, ruiz2023dreambooth}.
    \item \textbf{Data-mixing~\citep{gadre2023datacomp, sd3, li2024datacomplm}}. An alternative approach is to sample from the out-of-distribution data sources more sporadically than the in-distribution data. This has a similar effect to reducing the strength of the gradient updates that come from the imperfect samples. Again, this approach requires careful tuning of the mixing ratio, and it often performs suboptimally compared to more sophisticated learning techniques. 
    \item \textbf{Conditioning model on sample quality~\citep{podell2023sdxl, chen2023pixart, zheng2024any}.} Another interesting approach is to explicitly condition the model during training with a label indicating the quality or the data source of the sample. At inference time, we can produce in-distribution samples by conditioning the model on the target label. The hope is that due to parameter sharing, the model will learn to leverage some of the out-of-distribution samples without introducing bias to the sampling distribution due to the explicit conditioning on the correct label.
\end{itemize}

We compare against some of those natural baselines in our Experiments Section \ref{sec:experiments}. 
\PROV{Submission text moved here (page budget); `Before we proceed to the methods section' reworded because it now follows the methods}\ADD{We} \ADD{also} \ADD{note} that there are \textit{inference-time} and \textit{RL-based} methods for steering the distribution towards more desirable outcomes. Such techniques often trade coverage of the distribution for better sample quality. For the context of this paper, we primarily focus on training-time methods, and we underline that guidance~\citep{ho2022classifierfreediffusionguidance, classifier_guidance, alemohammad2024selfimproving} and RL techniques~\citep{black2023training, zhang2024large} can be combined with our findings.
\ifreview\par{\color{delcolor}\footnotesize\textsf{[Submission version:]} We compare against some of those natural baselines in our Experiments Section \ref{sec:experiments}. 
Before we proceed to the methods section, we underline that there are also \textit{inference-time} and \textit{RL-based} methods for steering the distribution towards more desirable outcomes. Such techniques often trade coverage of the distribution for better sample quality. For the context of this paper, we primarily focus on training-time methods, and we underline that guidance~\citep{ho2022classifierfreediffusionguidance, classifier_guidance, alemohammad2024selfimproving} and RL techniques~\citep{black2023training, zhang2024large} can be combined with our findings.}\par\fi

\subsection{Drifting Models}
\label{sec:drifting_appendix}
An alternative to the diffusion paradigm was recently proposed by~\citep{deng_generative_2026}. Instead of learning a sequence of estimators (as in diffusion), the authors of~\citep{deng_generative_2026} propose learning an one-step generative model $f_{u}$ that maps $\mathcal{N}(0, I_d)$ to the target distribution $p_{{0}}$. 

In particular, for any two distributions $p, q$, the authors define a drifting field $V_{p, q}$ as follows:
$$
V_{p,q}(x) = V_{p}^{+}(x) - V^{-}_{q}(x)
$$
$$
= \frac{1}{\mathbb{E}_{y^{+} \sim p} [k(x,y^{+})]} \mathbb{E}_{y^{+} \sim p}\!\left[k(x,y^{+})(y^{+} - x)\right] - \frac{1}{\mathbb{E}_{y^{-}\sim q} [k(x, y^{-})]} \mathbb{E}_{y^{-}\sim q}\!\left[k(x,y^{-})(y^{-} - x)\right]
$$

where $k(x,y)$ is a similarity kernel such as $\exp(-\tau ||x-y||^2)$. Intuitively, the first term measures the expected similarity of $x$ with samples from $p$ and the second term the expected similarity of $x$ with samples from $q$. 

One observation is that if the two distributions $p, q$ are equal, then the drifting field is $0$. The authors of~\citep{deng_generative_2026} use this insight to derive the following training objective:
$$
J(u) = \mathbb E_{Z \sim \mathcal N(0, I_d)}\left[ \left|\left|f_u(Z) - \text{sg}\left(f_u(Z) + V_{p_0, f_u \# \mathcal N(0, I_d)}(f_u(Z))\right) \right|\right|^2 \right].
\label{eq:drifting_objective}
$$
where $\text{sg}$ is the stop-gradient operator. One minimizer of this objective is to find a function $f_{u^*}$ that satisfies:
$$
f_{u^*} \# \mathcal N(0, I_d) = p_0,
$$
as desired. We underline that there are other (non-desired) solutions too, but empirically, the objective of Eq. \eqref{eq:drifting_objective} works well in practice.

We finally underline that Drifting Models can be generalized to map between any two distributions, i.e. the distribution $\mathcal N(0, I_d)$ can be replaced with any desired prior. 

\begin{algorithm}[!htp]
\caption{Pseudocode for the training of the drifting model.}
\textbf{
}
\label{alg:training_code}
\begin{lstlisting}
# f: generator
# y_good: [N_pos, D], data samples from target distribution e.g. clean data
# y_bad: [N, D], data samples from prior distribution e.g. low quality data

x = f(y_bad) # [N, D], mapped samples from the prior distribution
y_neg = x # reuse x as negatives

V = compute_V(x, y_good, y_bad)
x_drifted = stopgrad(x + V)

loss = mse_loss(x - x_drifted)
\end{lstlisting}
\label{alg:drifting_training}
\end{algorithm}

\section{Training Details}
\label{sec:appendix:training-details}

\PROV{Heading capitalization only}\subsection{Controlled \ADD{Experiments} on ImageNet}

\subsubsection{Dataset}

ImageNet \cite{imagenet} consists of 1,281,167 images of variable resolution from 1000 classes. For this experiment, we resized all images to 256x256 using Lanczos downsampling (via PIL).

\PROV{LaTeX layout only (\textbackslash\{\}clearpage)}\clearpage %
\subsubsection{Corruptions}
\label{sec:appendix:corruptions}

\emph{Fog corruption:}

We used the following additive fog implementation with a severity of 5.

\begin{algorithm}[H]\PROV{LaTeX fix: the submission used the same label twice}
\caption{
\textbf{PyTorch Plasma-fractal Fog helpers}
}
\label{alg:plasma_fog_helpers}
\begin{lstlisting}
def _next_power_of_2(x: int) -> int:
    return 1 if x == 0 else 2 ** (x - 1).bit_length()

def _plasma_fractal(mapsize: int = 256, wibbledecay: float = 3.0) -> np.ndarray:
    """Diamond-square fog heightmap.  Returns float32 array in [0, 1].

    Kept as NumPy because the algorithm is inherently sequential and only
    runs once per image (not per pixel), so there is no benefit to porting
    it to CUDA.  Identical to the original ``corruptions.py`` implementation.
    """
    assert mapsize & (mapsize - 1) == 0, "mapsize must be a power of 2"
    maparray = np.empty((mapsize, mapsize), dtype=np.float32)
    maparray[0, 0] = 0
    stepsize = mapsize
    wibble = 100.0

    def wibbledmean(array: np.ndarray) -> np.ndarray:
        return array / 4 + wibble * np.random.uniform(-wibble, wibble, array.shape)

    def fillsquares() -> None:
        cornerref = maparray[0:mapsize:stepsize, 0:mapsize:stepsize]
        squareaccum = cornerref + np.roll(cornerref, shift=-1, axis=0)
        squareaccum += np.roll(squareaccum, shift=-1, axis=1)
        maparray[stepsize // 2:mapsize:stepsize,
                 stepsize // 2:mapsize:stepsize] = wibbledmean(squareaccum)

    def filldiamonds() -> None:
        ms = maparray.shape[0]
        drgrid = maparray[stepsize // 2:ms:stepsize, stepsize // 2:ms:stepsize]
        ulgrid = maparray[0:ms:stepsize, 0:ms:stepsize]
        ldrsum = drgrid + np.roll(drgrid, 1, axis=0)
        lulsum = ulgrid + np.roll(ulgrid, -1, axis=1)
        maparray[0:ms:stepsize,
                 stepsize // 2:ms:stepsize] = wibbledmean(ldrsum + lulsum)
        tdrsum = drgrid + np.roll(drgrid, 1, axis=1)
        tulsum = ulgrid + np.roll(ulgrid, -1, axis=0)
        maparray[stepsize // 2:ms:stepsize,
                 0:ms:stepsize] = wibbledmean(tdrsum + tulsum)

    while stepsize >= 2:
        fillsquares()
        filldiamonds()
        stepsize //= 2
        wibble /= wibbledecay

    maparray -= maparray.min()
    return maparray / maparray.max()
\end{lstlisting}
\end{algorithm}

\begin{algorithm}[H]
\caption{
\textbf{PyTorch Plasma-fractal Fog main}
}
\label{alg:plasma_fog}
\begin{lstlisting}
def plasma_fog(images: torch.Tensor, severity: int = 3) -> torch.Tensor:
    """Plasma-fractal fog corruption.

    A per-image fog layer is generated on the CPU with the diamond-square
    algorithm and added to the image on whatever device it resides on.

    severity 0 -> no fog;  severity 9 -> near-total whiteout.
    """
    params = [
        (0.0, 2.0),   # severity 0 - identity
        (1.5, 2.0),
        (2.0, 2.0),
        (2.5, 1.7),
        (2.5, 1.5),
        (3.0, 1.4),
        (3.5, 1.3),
        (4.0, 1.2),
        (4.5, 1.1),
        (5.0, 1.0),
    ]
    intensity, wibbledecay = params[severity]
    if intensity == 0.0:
        return images.clone()

    B, C, H, W = images.shape
    map_size = _next_power_of_2(max(H, W))

    # Work in [0, 1] to match the original's ``arr / 255.0`` arithmetic.
    arr = (images + 1.0) / 2.0                            # [-1, 1] -> [0, 1]

    # Generate an independent fog layer per image.
    fog_layers = []
    for _ in range(B):
        fog_np = _plasma_fractal(mapsize=map_size, wibbledecay=wibbledecay)[:H, :W]
        fog_layers.append(torch.from_numpy(fog_np))
    # (B, H, W)  -> (B, 1, H, W) for broadcasting over channels
    fog = torch.stack(fog_layers).unsqueeze(1).to(images.device, images.dtype)

    # Per-image max (matching the original's scalar ``arr.max()``).
    max_val = arr.view(B, -1).max(dim=1).values.view(B, 1, 1, 1)

    arr = arr + intensity * fog
    arr = arr * max_val / (max_val + intensity)

    return arr.clamp(0.0, 1.0) * 2.0 - 1.0                # [0, 1] -> [-1, 1]
\end{lstlisting}
\end{algorithm}

\PROV{LaTeX layout only (\textbackslash\{\}needspace)}\needspace{0.5\textheight}
And here are some examples of the corruption from the ImageNet validation set

\begin{figure}[H]
    \centering
    \includegraphics[width=\linewidth]{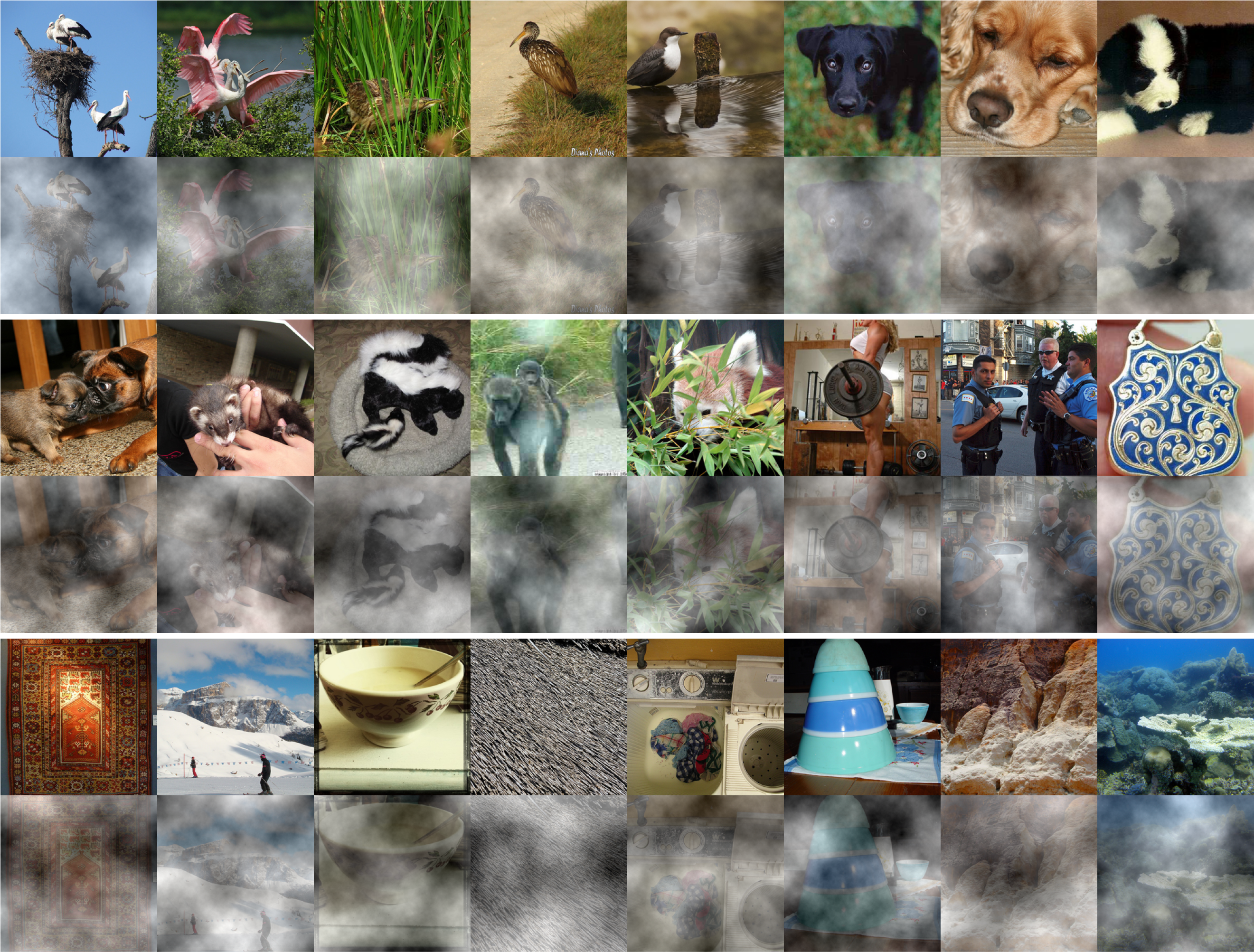}
    \caption{Examples of fog corrupted images}
    \label{fig:fog-corruption-example}
\end{figure}

\PROV{LaTeX layout only (\textbackslash\{\}needspace)}\needspace{0.6\textheight}
\emph{Blur corruption:}

We used the following gaussian blur implementation with a severity of 3.

\begin{algorithm}[H]\PROV{LaTeX fix: approx sign in the listing replaced by \textasciitilde{} (missing glyph)}
\caption{
\textbf{PyTorch Gaussian Blur}
}
\label{alg:gaussian_blur}
\begin{lstlisting}
def _gaussian_kernel_1d(sigma: float, kernel_size: int) -> torch.Tensor:
    """Normalised 1-D Gaussian kernel."""
    x = torch.arange(kernel_size, dtype=torch.float64) - (kernel_size - 1) / 2.0
    kernel = torch.exp(-0.5 * (x / sigma) ** 2)
    return (kernel / kernel.sum()).float()

def gaussian_blur(images: torch.Tensor, severity: int = 3) -> torch.Tensor:
    """Gaussian blur matching ``PIL.ImageFilter.GaussianBlur(radius=...)``.

    Pillow uses ``kernel_size = 2 * radius + 1`` and internally derives
    ``sigma ~ 0.4 * radius + 0.6``.  We reproduce both here with a
    separable depthwise convolution.
    """
    radius = [0, 1, 2, 3, 5, 7, 10, 14, 19, 25][severity]
    if radius == 0:
        return images.clone()

    kernel_size = 2 * radius + 1
    sigma = 0.4 * radius + 0.6

    k1d = _gaussian_kernel_1d(sigma, kernel_size)
    C = images.shape[1]
    # Separable: vertical then horizontal, applied per-channel.
    k_h = k1d.view(1, 1, kernel_size, 1).expand(C, 1, -1, -1).to(images.device, images.dtype)
    k_w = k1d.view(1, 1, 1, kernel_size).expand(C, 1, -1, -1).to(images.device, images.dtype)

    pad = radius
    out = F.pad(images, [0, 0, pad, pad], mode='reflect')
    out = F.conv2d(out, k_h, groups=C)
    out = F.pad(out, [pad, pad, 0, 0], mode='reflect')
    out = F.conv2d(out, k_w, groups=C)
    return out
\end{lstlisting}
\end{algorithm}

\PROV{LaTeX layout only (\textbackslash\{\}needspace)}\needspace{0.5\textheight}
And here are some examples of the corruption from the ImageNet validation set

\begin{figure}[H]
    \centering
    \includegraphics[width=\linewidth]{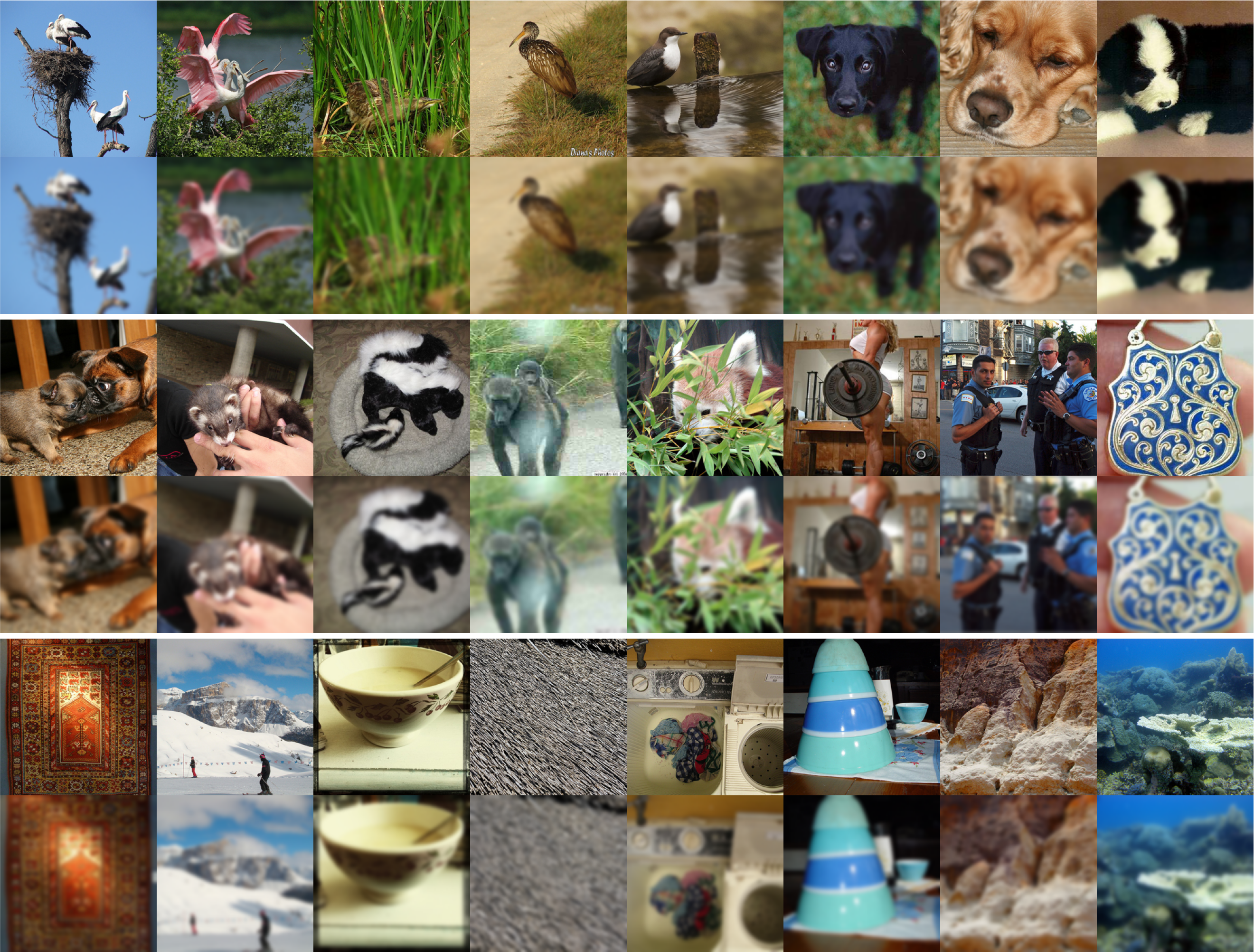}
    \caption{Examples of blur corrupted images}
    \label{fig:blur-corruption-example}
\end{figure}

\PROV{Heading capitalization only}\subsubsection{Diffusion \ADD{Model}}

\emph{Architecture:} We used the architecture of EDM2 \cite{karras_analyzing_2024,karras2022elucidatingdesignspacediffusionbased}, specifically the XXL-512 configuration. It is a denoising U-Net with $\sim$ 1.4B parameters.

\emph{Training algorithm:} We used a diffusion training algorithm with x0-prediction, the Variance Exploding (VE) formulation, and the EDM2 normalization. We trained all models unconditionally except the corruption-conditional model, which was trained conditioned on the corruption label. The models were trained for about $\sim$ 1B img with batch size 2048. The learning rate was 0.0065 using the Adam optimizer.

\emph{Inference algorithm:} We used the EDM2 ODE sampler (Heun) with 32 steps. We also used the EDM2 model EMA weights with parameter 0.100. The corruption conditional model was evaluated using CFG guidance \cite{ho2022classifierfreediffusionguidance} 1.0 i.e. no guidance.

\emph{Compute and training time:} Training the XXL-512 model took $\sim$ 4.5 days on 8xH100 GPUs.

\PROV{Heading capitalization only}\subsubsection{Drifting \ADD{Model}}

\emph{Architecture:} We used the latents ablation configuration of the drifting paper \cite{deng_generative_2026}. It is a diffusion transformer with input size 32x32x4, patch size 2, hidden size 768, depth 12, num heads 12, mlp ratio 4.0, out channels 4, and approximately 133M parameters.

\emph{Training algorithm}: We used the latent drifting algorithm with the latents ablation config. Specifically, we used 64 positives  per sample, 16 negatives per sample (on top of the generated images), a positive bank size (per class) of 128, and a negative bank size of 1000. We trained for 30000 iterations. The learning rate was 0.0002 using the Adam optimizer, with 5000 warmup steps.

\emph{Inference algorithm}: Drifting models are natively single step generators. We used the CFG algorithm in-built into the drifting model\PROV{Correction approved by Adrian: the transported training data were generated with guidance 1.0 (the submission said 1.5)}\ADD{~\cite{ho2022classifierfreediffusionguidance}} with guidance \ADD{scale} \ADD{1.0, \ie, no guidance, to transport the training data}.
\ifreview\par{\color{delcolor}\footnotesize\textsf{[Submission version:]} \emph{Inference algorithm}: Drifting models are natively single step generators. We used the CFG algorithm in-built into the drifting model with guidance \cite{ho2022classifierfreediffusionguidance} 1.5.}\par\fi

\emph{Compute and training time:} Training the drifting model took $\sim$ 15 hours on 4xH200 GPUs.

\PROV{Heading capitalization only}\subsection{Out-of-\ADD{Distribution} \ADD{Data} \ADD{Experiments} with AFHQ}

\subsubsection{Dataset}

Animal Faces HQ (AFHQ) \cite{afhq} consists of 16130 high-quality dog, cat, and wildlife images at 512×512 resolution. However, for our experiments we only use the 5653 cat images and 5239 dog images. We also resize them to 256x256 for computational reasons.

\PROV{Heading capitalization only}\subsubsection{Diffusion \ADD{Model}}

\emph{Architecture:} We used the architecture of EDM2 \cite{karras_analyzing_2024,karras2022elucidatingdesignspacediffusionbased}, specifically the XXS-512 configuration. It is a denoising U-Net with $\sim$ 30M parameters.

\emph{Training algorithm:} We used a diffusion training algorithm with x0-prediction, the Variance Exploding (VE) formulation, and the EDM2 normalization. We trained all models unconditionally except the corruption-conditional model, which was trained conditioned on the corruption label. The models were trained for about $\sim$ 2B img with batch size 2048. The learning rate was 0.0170 using the Adam optimizer.

\emph{Inference algorithm:} We used the EDM2 ODE sampler (Heun) with 32 steps. We also used the EDM2 model EMA weights with parameter 0.100. The corruption conditional model was evaluated using CFG guidance \cite{ho2022classifierfreediffusionguidance} 1.0 i.e. no guidance.

\emph{Compute and training time:} Training the XXS-512 model took $\sim$ 3.5 days on 8xV100 GPUs.

\PROV{Heading capitalization only}\subsubsection{Drifting \ADD{Model}}

\emph{Architecture:} We used the latents ablation configuration of the drifting paper \cite{deng_generative_2026}. It is a diffusion transformer with input size 32x32x4, patch size 2, hidden size 768, depth 12, num heads 12, mlp ratio 4.0, out channels 4, and approximately 132M parameters.

\emph{Training algorithm}: We used the latent drifting algorithm with the latents ablation config adapted to a single-class setting. Specifically, we used 64 positives per sample, 0 additional negatives (just the generated images), a positive bank size of 1000, and no negative bank as no additional negatives were used. We trained for 30000 iterations. The learning rate was 0.0002 using the Adam optimizer, with 5000 warmup steps.

\emph{Inference algorithm}: Drifting models are natively single step generators. We used no CFG, as this experiment had no classes (the prior and target distributions are each a single class).

\emph{Compute and training time:} Training the drifting model took $\sim$ 15 hours on 4xH200 GPUs.

\PROV{Heading capitalization only}\subsection{Aesthetics \ADD{Experiment} on ImageNet}

\subsubsection{Dataset}

ImageNet \cite{imagenet} consists of 1,281,167 images of variable resolution from 1000 classes. For this experiment, we resized all images to 256x256 using Lanczos downsampling (via PIL).

\PROV{Heading capitalization only}\subsubsection{Diffusion \ADD{Model}}

\emph{Architecture:} We used the architecture of EDM2 \cite{karras_analyzing_2024,karras2022elucidatingdesignspacediffusionbased}, specifically the XS-512 configuration. It is a denoising U-Net with $\sim$ 118M parameters.

\emph{Training algorithm:} We used a diffusion training algorithm with x0-prediction, the Variance Exploding (VE) formulation, and the EDM2 normalization. We trained all models unconditionally. The models were trained for about $\sim$ 2B img with batch size 2048. The learning rate was 0.0120 using the Adam optimizer.

\emph{Inference algorithm:} We used the EDM2 ODE sampler (Heun) with 32 steps. We also used the EDM2 model EMA weights with parameter 0.100. The corruption conditional model was evaluated using CFG guidance \cite{ho2022classifierfreediffusionguidance} 1.0 i.e. no guidance.

\emph{Compute and training time:} Training the XS-512 model took $\sim$ 2.2 days on 8xH100 GPUs.

\PROV{Heading capitalization only}\subsubsection{Drifting \ADD{Model}}

\emph{Architecture:} We used the latents ablation configuration of the drifting paper \cite{deng_generative_2026}. It is a diffusion transformer with input size 32x32x4, patch size 2, hidden size 768, depth 12, num heads 12, mlp ratio 4.0, out channels 4, and approximately 133M parameters.

\emph{Training algorithm}: We used the latent drifting algorithm with the latents ablation config. Specifically, we used 64 positives  per sample, 16 negatives per sample (on top of the generated images), a positive bank size (per class) of 128, and a negative bank size of 1000. We trained for \PROV{Correction approved by Adrian: the settings the aesthetic transport map actually used (the submission said 30k / 2e-4 / 5k)}\ADD{40000} iterations. The learning rate was \ADD{0.0001} using the Adam optimizer, with \ADD{10000} warmup steps.
\ifreview\par{\color{delcolor}\footnotesize\textsf{[Submission version:]} \emph{Training algorithm}: We used the latent drifting algorithm with the latents ablation config. Specifically, we used 64 positives  per sample, 16 negatives per sample (on top of the generated images), a positive bank size (per class) of 128, and a negative bank size of 1000. We trained for 30000 iterations. The learning rate was 0.0002 using the Adam optimizer, with 5000 warmup steps.}\par\fi

\emph{Inference algorithm}: Drifting models are natively single step generators. We used the CFG algorithm in-built into the drifting model with guidance \cite{ho2022classifierfreediffusionguidance} 1.5.

\emph{Compute and training time:} Training the drifting model took $\sim$ 15 hours on 4xH200 GPUs.

\PROV{LaTeX only: label for cross-references}\section{Evaluation Metrics}
\label{sec:appendix:metrics}

\subsection{FID and DINOv2 FD}

Fréchet Inception Distance (FID)~\cite{heusel2018ganstrainedtimescaleupdate} and DINOv2 Fréchet Distance (DINOv2 FD) ~\cite{stein2023exposingflawsgenerativemodel,oquab2024dinov2learningrobustvisual} measure the difference between two distributions, in this case the generated and real image distributions. Features are extracted from both sets of images using a specific network (Inception-v3 or DINOv2 respecively), which are then modelled as a multivariate Gaussian by computing a mean and covariance matrix. The final distance is the 
Fréchet (Wasserstein-2) distance between the two feature multivariate Gaussians of the generated and real images

\begin{equation}
    \text{FD} = \|\mu_r - \mu_g\|^2 
    + \text{Tr}\!\left(
        \Sigma_r + \Sigma_g 
        - 2\left(\Sigma_r \Sigma_g\right)^{1/2}
    \right)
\end{equation}

\noindent where $\mu_r, \Sigma_r$ and $\mu_g, \Sigma_g$ are the mean and 
covariance of the real and generated feature distributions, respectively. 

Both FID and DINOv2 FD measure image quality / realistic-ness as well as diversity jointly within the same number. Thus, models which train on a small subset of the reference distribution, such as those obtained using the filtering method, or on a corrupted distribution, such as those obtained with too small a $\sigma_{\min}$, will obtain poor (high) FID and DINOv2 FD.

We measure FID and DINOv2 FD with respect to both the training set (labeled FID and DINOv2 FD in our tables) and the validation set (labeled as Val FID and Val DINOv2 FD in our tables). The first measures how well the model learned its own training distribution, while the second is a better measure of generalization as it uses a reference distribution of samples not seen during training.

\PROV{LaTeX only: PDF-bookmark fix}\subsection{Memorization (sim \ADD{\texorpdfstring{$>0.8$}{> 0.8}})}
\ifreview\par{\color{delcolor}\footnotesize\textsf{[Submission version:]} \textbf{Memorization (sim $>0.8$)}}\par\fi

Our memorization metric measures the fraction of generated samples with greater than $0.8$ DINOv2 cosine similarity with some image in the training set.

\begin{equation}
    \text{Mem}_{0.8} = \frac{1}{|\phi_g|}\sum_{x \in \phi_g} \mathbf{1}\!\left[\max_{y \in \phi_r} \operatorname{cossim}\!\left(f(x),\, f(y)\right) > 0.8\right]
\end{equation}
where $f(\cdot)$ denotes the DINOv2 embedding of an image. The selection of $0.8$ as a threshold is heuristic, but visually we have seen that it generally works well.

\subsection{Vendi Score}

The Vendi Score (VS) \cite{friedman2023vendiscorediversityevaluation} is a diversity metric defined
as the exponential of the von~Neumann entropy of the normalised similarity matrix given by some embedding.
Given $n$ samples and an embedding function $f : \mathcal{X} \to \mathbb{R}^d$
(e.g.\ DINOv2 \cite{oquab2024dinov2learningrobustvisual}), we first calculate the cosine-similarity
Gram matrix $K_{ij} = \operatorname{cossim}\!\left(f(x),\, f(y)\right)$
and its normalisation $\hat{K} = K/\operatorname{tr}(K)$. The Vendi Score is then given by
\begin{equation}
    \mathrm{VS}(X, f) = \exp\!\!\left(-\sum_{i=1}^{n} \lambda_i \log \lambda_i\right).
\end{equation}
where $\lambda_1,\dots,\lambda_n$ are the eigen values of $\hat{K}$. The Vendi Score ranges from $1$ (all samples identical in embedding space) to $n$
(maximally dissimilar), and can be roughly interpreted as the effective sample size.

\subsection{Class (CLIP) Alignment}

The Class Alignment metric uses CLIP \cite{radford2021learningtransferablevisualmodels} as a zero-shot classifier between two (or any number) of classes. For each class, we obtain an anchor text embedding by averaging CLIP text features of 28
prompt templates e.g., \textit{``a photo of a \{classname\}''}, \textit{``a dark photo
of a \{classname\}''}, \textit{``art of a \{classname\}''} where classname is something like "cat" or "dog", and then assign a probabiltiy to each image via
a tempered softmax over the cosine similarities:

\begin{equation}
    \operatorname{ClassAlign}(\phi_g) = \frac{1}{|\phi_g|}\sum_{x \in \phi_g}
    \frac{e^{\operatorname{cossim}(\operatorname{CLIP_{img}}(x),\, \mathbf{t}_1) / \tau}}
         {e^{\operatorname{cossim}(\operatorname{CLIP_{img}}(x),\, \mathbf{t}_1) / \tau}
        + e^{\operatorname{cossim}(\operatorname{CLIP_{img}}(x),\, \mathbf{t}_2) / \tau}}
\end{equation}

where $\phi_g$ is the generated image set, $\operatorname{CLIP_{img}}(\cdot)$ is the CLIP image embedding, $\mathbf{t}_1,
\mathbf{t}_2$ are the class anchor text embeddings, and $\tau =
1/e^{s}$ with $s$ the learned CLIP logit scale. A score close to $\mathcal{A}=1.0$
means the images are overwhelmingly of a specific class.

\subsection{Aesthetic score}

Aesthetic Score predicts the perceived visual quality of an image by
passing its CLIP image embedding through a small MLP regressor trained on
human aesthetic ratings~\cite{schuhmann2022laion5bopenlargescaledataset,schuhmann2022improvedaesthetic}. We report the score for a set
$\phi_g$ of generated images as the mean score among images of the set:
\begin{equation}
    \operatorname{AestheticScore}(\phi_g) = \frac{1}{|\phi_g|}\sum_{x \in \phi_g}
    \operatorname{MLP}\!\left(\operatorname{CLIP_{img}}(x)\right)
\end{equation}
Higher values indicate
greater predicted aesthetic quality.

\PROV{Error bars as in the rebuttal (reply to uygY, `Missing Error Bars' and `Table 2 training redundancy'; reply to oZkX, statistical robustness) and the submission checklist (inference redundancy)}\ADDBEGIN \subsection{Error Bars}
\label{sec:appendix:error-bars}\ADDEND

\PROV{Error bars as in the rebuttal (reply to uygY, `Missing Error Bars' and `Table 2 training redundancy'; reply to oZkX, statistical robustness) and the submission checklist (inference redundancy)}\ADDBEGIN Training diffusion models at the ImageNet scale is too expensive for multiple training runs, so the error bars of Table~\ref{tab:controlled-corruption-fog-performance-comparison} capture inference redundancy: FID and DINOv2 FD are computed on several sets of generated samples with different seeds, and we report their mean and standard deviation. For AFHQ (Table~\ref{tab:ood-dog-to-cat-performance-comparison}), we report the same inference redundancy for all models and, in Section~\ref{sec:experiments_ood}, compare the two main models (Conditional and \methodname with $\sigma_{\min} = 0.094$) over 3 training seeds with Welch's $t$-test.\ADDEND

\PROV{New appendix collecting the rebuttal's additional results}\ADDBEGIN \section{Additional Results}
\label{sec:appendix:additional-results}\ADDEND

\PROV{Rebuttal: reply to pftM, `Sweeping for the Optimal Noise Level', reply to oZkX, `Efficient Noise Threshold Selection' (proxy vs. true training on blur, Spearman 0.7 / 1.0)}\ADDBEGIN \subsection{Selecting \texorpdfstring{$\sigma_{\min}$}{sigma\_min} efficiently with an inference-based sweep}
\label{sec:appendix:sigma-proxy}\ADDEND

\PROV{Rebuttal: reply to pftM, `Sweeping for the Optimal Noise Level', reply to oZkX, `Efficient Noise Threshold Selection' (proxy vs. true training on blur, Spearman 0.7 / 1.0)}\ADDBEGIN Table~\ref{tab:sigma-proxy} compares the two-network sweep of Algorithm~\ref{alg:self-cleaning} with models trained at each $\sigma_{\min}$ (Figure~\ref{fig:controlled-corruption-blur-sweep}) in the 90\% blur setting. The sweep generates with a model trained on all the data at noise levels above $\sigma_{\mathrm{th}}$ and with its HQ fine-tune below. It selects the same $\sigma_{\min}$ for both metrics (0.397 for FID, 0.670 for DINOv2 FD); the Spearman rank correlation between the two columns is 0.7 for FID and 1.0 for DINOv2 FD. The sweep thus needs only the pretraining and HQ fine-tuning runs that standard pipelines already include, the generation of samples at each threshold, and one final fine-tuning run at the selected $\sigma_{\min}$, instead of one training run per candidate value.\ADDEND

\PROV{Rebuttal: reply to pftM, `Sweeping for the Optimal Noise Level', reply to oZkX, `Efficient Noise Threshold Selection' (proxy vs. true training on blur, Spearman 0.7 / 1.0)}\ADDBEGIN \begin{table}[!htp]\ADDON
    \centering
    \caption{Two-network sweep versus training at each $\sigma_{\min}$, 90\% blur.}
    \label{tab:sigma-proxy}
    \small
\begin{tabular}{c c c c c}
    \toprule
    & \multicolumn{2}{c}{\textbf{FID} $\downarrow$} & \multicolumn{2}{c}{\textbf{DINOv2 FD} $\downarrow$} \\
    \cmidrule(lr){2-3} \cmidrule(lr){4-5}
    $\boldsymbol{\sigma_{\min}}$ & \textbf{Two-network sweep} & \textbf{Trained} & \textbf{Two-network sweep} & \textbf{Trained} \\
    \midrule
    0.000 & 26.25          & 20.00          & 561.92          & 498.29          \\
    0.186 & 23.27          & 20.13          & 492.96          & 488.36          \\
    0.397 & \textbf{22.14} & \textbf{18.14} & 455.65          & 432.69          \\
    0.670 & 23.43          & 21.42          & \textbf{451.04} & \textbf{393.88} \\
    2.415 & 27.96          & 27.65          & 456.53          & 446.96          \\
    \bottomrule
\end{tabular}

\end{table}\ADDEND

\PROV{Rebuttal, reply to oZkX, `Explanation of Strong Experimental Performance', reworded}\ADDBEGIN \subsection{Why Transport Improves the FID of the Corrupted Data}
\label{sec:appendix:fid-transported}\ADDEND

\PROV{Rebuttal, reply to oZkX, `Explanation of Strong Experimental Performance', reworded}\ADDBEGIN In the fog setting, the FID of the transported data is much lower than that of the foggy data (3.86 vs.\ 64.35, Figure~\ref{fig:controlled-corruption-fog-visual-comparison}), although the transported images show artifacts. A foggy image $Y_0$ retains most of the information of its clean version $X_0$, $H(X_0 \mid Y_0) \ll H(X_0)$, so it is easy for a model to recover the clean image from the foggy one. Yet the fog is a large perturbation in feature space: $\|f(X_0) - f(Y_0)\|^2$ is large for the Inception features $f$ used by FID. Hence even an imperfect map, which removes the fog but introduces artifacts, improves FID drastically, and the noise of Stage 2 masks the remaining artifacts.\ADDEND

\PROV{Rebuttal, reply to uygY, `Dogs and Cats Experiment with No Transport', reworded}\ADDBEGIN \subsection{Dogs and Cats without Transport}
\label{sec:appendix:dogs-no-transport}\ADDEND

\PROV{Rebuttal, reply to uygY, `Dogs and Cats Experiment with No Transport', reworded}\ADDBEGIN Without a transport map, there are three ways to use the dogs of Section~\ref{sec:experiments_ood}. (i) Mixing dogs and cats without noise gives a model that generates dogs in proportion to their share of the data, whereas the target is cats. (ii) Mixing them with noise, as in Ambient Omni, requires $\sigma_{\min} \to \infty$ for the dogs, because dogs and cats differ mainly in the low frequencies, for which Ambient Omni fails; this discards the dogs, \ie, it reduces to filtering. (iii) Conditioning on the species label is the Conditional baseline, which is modestly worse than our method in Table~\ref{tab:ood-dog-to-cat-performance-comparison} and much worse in the fog setting (Table~\ref{tab:controlled-corruption-fog-performance-comparison}).\ADDEND

\PROV{Rebuttal: reply to uygY, `Systematic Noise Ablation' (sigma\_min 0.094 / 0.129 / 0.186 = 97.5 / 95 / 90\%) and `Table 2 training redundancy' (3 seeds, Welch)}\ADDBEGIN \subsection{AFHQ: Noise Levels and Training Seeds}
\label{sec:appendix:afhq-seeds}\ADDEND

\PROV{Rebuttal: reply to uygY, `Systematic Noise Ablation' (sigma\_min 0.094 / 0.129 / 0.186 = 97.5 / 95 / 90\%) and `Table 2 training redundancy' (3 seeds, Welch)}\ADDBEGIN In Table~\ref{tab:ood-dog-to-cat-performance-comparison}, $\sigma_{\min} = 0$ trains on the transported dogs at all noise levels (transport only), and $\sigma_{\min} = 0.094$, $0.129$ and $0.186$ use them for 97.5\%, 95\% and 90\% of the diffusion training times. Of these values, $\sigma_{\min} = 0.094$ gives the highest diversity, both among the noise levels of \methodname and compared with the baselines. Table~\ref{tab:afhq-training-seeds} repeats the comparison of the two main models over 3 training seeds: the Vendi gain of \methodname over Conditional and its lower aesthetic score are statistically significant, while the difference in class alignment is not.\ADDEND

\PROV{Rebuttal: reply to uygY, `Systematic Noise Ablation' (sigma\_min 0.094 / 0.129 / 0.186 = 97.5 / 95 / 90\%) and `Table 2 training redundancy' (3 seeds, Welch)}\ADDBEGIN \begin{table}[!htp]\ADDON
    \centering
    \caption{AFHQ over 3 training seeds: mean $\pm$ standard deviation and Welch's $t$-test.}
    \label{tab:afhq-training-seeds}
    \small
\begin{tabular}{l c c c c}
    \toprule
    \textbf{Method} & $\boldsymbol{\sigma_{\min}}$ & \textbf{Vendi Score} $\uparrow$ & \textbf{Aes. Score} $\uparrow$ & \textbf{Class Alignment} $\uparrow$ \\
    \midrule
    \methodname~(Ours) & 0.094 & $\mathbf{41.25 \pm 0.20}$ & $4.801 \pm 0.007$ & $0.9931 \pm 0.0019$ \\
    Conditional & 0.000 & $38.32 \pm 0.76$ & $\mathbf{4.919 \pm 0.012}$ & $0.9923 \pm 0.0046$ \\
    \midrule
    $p$-value (Welch, $n = 3$) & -- & 0.017 & 0.0006 & 0.80 (n.s.) \\
    \bottomrule
\end{tabular}

\end{table}\ADDEND

\PROV{Rebuttal: reply to pftM, `Different Transport Maps', reply to oZkX, `Alternative Transport Maps', `Effect of Amount of Clean Data', `Additional Corruptions' (incl. its remarks; `milder' corrects the rebuttal's `worse', approved by Adrian)}\ADDBEGIN \subsection{Transport-Map Ablations}
\label{sec:appendix:transport-ablations}\ADDEND

\PROV{Rebuttal: reply to pftM, `Different Transport Maps', reply to oZkX, `Alternative Transport Maps', `Effect of Amount of Clean Data', `Additional Corruptions' (incl. its remarks; `milder' corrects the rebuttal's `worse', approved by Adrian)}\ADDBEGIN Section~\ref{sec:ablations} evaluates transport maps by their restoration score, the median LPIPS~\citep{zhang2018unreasonable} between each transported image and its clean target (Tables~\ref{tab:transport-families}--\ref{tab:transport-corruptions}). The maps are trained with 10\% clean and 90\% corrupted images (5\% or 20\% clean in Table~\ref{tab:transport-clean-fraction}).
\begin{itemize}[leftmargin=*]
    \item \textbf{Drifting:} the drifting transport map of our experiments.
    \item \textbf{Paired RF:} paired rectified flow (flow matching)~\citep{liu2022flow}, trained on (corrupted, clean) pairs, as a skyline reference.
    \item \textbf{Unpaired RF:} unpaired rectified flow (flow matching)~\citep{liu2022flow}.
    \item \textbf{CycleGAN}~\citep{zhu2017unpaired}.
\end{itemize}
The choice of the transport map matters, with drifting models outperforming the other unpaired maps (Table~\ref{tab:transport-families}). Still, any reasonable map improves over the two alternatives of training on the untransported samples (the foggy input) and discarding the OOD samples. Less clean data degrades the map, but it remains much better than the foggy input (Table~\ref{tab:transport-clean-fraction}). Across corruptions (Table~\ref{tab:transport-corruptions}), the weaker fog is easier to correct than the stronger one; surprisingly, the color shift has a slightly worse restoration score and FID than the weaker fog, despite a milder initial corruption (lower corruption score and FID), although the two are close.\ADDEND

\PROV{Corruption settings as named in the rebuttal (gaussian-noise std 0.30, colorshift HSV+180, fog-3)}\ADDBEGIN Tables~\ref{tab:transport-clean-fraction} and~\ref{tab:transport-corruptions} use drifting transport maps trained with 5\% or 20\% clean data, or on data corrupted by fog of severity 3, additive Gaussian noise (standard deviation 0.30) or a color shift (HSV hue rotation by $180^\circ$).\ADDEND

\PROV{Rebuttal, reply to pftM, `Different Transport Maps' (median LPIPS table)}\ADDBEGIN \begin{table}[!htp]\ADDON
    \centering
    \caption{Transport families, fog (severity 5). \small{Median LPIPS of the transported images to their clean versions. Paired RF uses (corrupted, clean) pairs and serves as a skyline reference.}}
    \label{tab:transport-families}
    \small
\begin{tabular}{l c}
    \toprule
    \textbf{Map} & \textbf{LPIPS} $\downarrow$ \\
    \midrule
    Corrupted input      & 0.4981 \\
    Paired RF (skyline)  & 0.1073 \\
    \midrule
    Drifting             & 0.2915 \\
    Unpaired RF          & 0.3374 \\
    CycleGAN             & 0.4011 \\
    \bottomrule
\end{tabular}

\end{table}\ADDEND

\PROV{Rebuttal tables: reply to oZkX, `Effect of Amount of Clean Data'; reply to uygY / oZkX, `Additional Corruptions'}\ADDBEGIN \begin{table}[!htp]\ADDON
    \begin{minipage}[t]{0.42\linewidth}
        \centering
        \caption{Fraction of clean data for the drifting transport, fog (severity 5).}
        \label{tab:transport-clean-fraction}
        \small\setlength{\tabcolsep}{4pt}
\begin{tabular}{c c}
    \toprule
    \textbf{Clean} & \textbf{LPIPS} $\downarrow$ \\
    \midrule
    5\%  & 0.214 \\
    10\% & 0.192 \\
    20\% & 0.182 \\
    \midrule
    Foggy input & 0.498 \\
    \bottomrule
\end{tabular}

    \end{minipage}\hfill
    \begin{minipage}[t]{0.54\linewidth}
        \centering
        \caption{Drifting transport on other corruptions (10\% clean): corrupted $\to$ transported.}
        \label{tab:transport-corruptions}
        \small\setlength{\tabcolsep}{4pt}
\begin{tabular}{l c c}
    \toprule
    \textbf{Corruption} & \textbf{LPIPS} $\downarrow$ & \textbf{FID} $\downarrow$ \\
    \midrule
    Fog, severity 5        & $0.498 \to 0.192$ & $69.1 \to 4.29$ \\
    Fog, severity 3        & $0.392 \to 0.148$ & $26.4 \to 2.3$  \\
    Gaussian noise         & $0.800 \to 0.277$ & $74.5 \to 11.0$ \\
    Color shift            & $0.319 \to 0.206$ & $16.7 \to 2.7$  \\
    \bottomrule
\end{tabular}

    \end{minipage}
\end{table}
\FloatBarrier\ADDEND

\section{LLM Usage Declaration}
\label{sec:llm-usage}

We used LLMs for coding, brainstorming, manuscript editing\PROV{Adrian's edit: `rewriting' added}\ADD{, rewriting}, and assistance during the development of the theory but all the outputs were checked by the authors and there was a human in the loop. Specific usages were: Implementing standard methods, Proving theorems, Drafting sections of the paper, Editing (e.g., grammar, spelling, word choice), Visualizing results for submission, Facilitating or running experiments, Understanding technical concepts.
\ifreview\par{\color{delcolor}\footnotesize\textsf{[Submission version:]} We used LLMs for coding, brainstorming, manuscript editing, and assistance during the development of the theory but all the outputs were checked by the authors and there was a human in the loop. Specific usages were: Implementing standard methods, Proving theorems, Drafting sections of the paper, Editing (e.g., grammar, spelling, word choice), Visualizing results for submission, Facilitating or running experiments, Understanding technical concepts.}\par\fi

\section{Societal Impact}
\label{sec:social-impact}
Given that (1) all the datasets we used are in the public domain and (2) prior works have already made public models trained on this data, we do not believe our work introduces extra risks that do not already exist. Positive impact of our work includes pushing the envelope of generative models in domains, like science, where collecting large-scale high-quality datasets is challenging \cite{ambient_proteins,wang2023scientific}.

\section{Limitations}
\label{sec:limitations}

While the use of our method (transport map plus noise plus corruption-aware training) extracts more valuable knowledge from low-quality or out-of-distribution data than alternatives, it still has limitations. Errors in the transport map may require a large amount of noise to mask, limiting benefits. Enough added noise always reduces to the filtering baseline.

There is also a memorization trade-off. A transport map trained with few target samples naturally decreases diversity by mapping the prior distribution to a narrower output which the model anchors on. Thus, our method memorizes more than the Conditional and HQ finetuning baselines. However, we also note that tuning $\sigma(t_{\text{min}})$ helps decrease memorization.

Our method also requires a key hyperparameter in $\sigma(t_{\text{min}})$. For best results, this should be decided via sweeping, although this is expensive computationally \PROV{Rebuttal: reply to pftM, `Sweeping for the Optimal Noise Level', reply to oZkX, `Efficient Noise Threshold Selection' (proxy vs. true training on blur, Spearman 0.7 / 1.0)}\ADD{when every candidate value requires a training run, as in our experiments}. \ADD{The two-network sweep of Section~\ref{sec:practical_details} is} much cheaper, and \ADD{on} \ADD{blur} \ADD{it selects the same values as training (Appendix~\ref{sec:appendix:sigma-proxy}). Our sweeps rank thresholds by FID and DINOv2 FD w.r.t.\ ground-truth statistics. When not available in practice, they may} be \ADD{substituted} \ADD{by} \ADD{a} \ADD{reward-based} \ADD{evaluation,} \ADD{as} \ADD{for} \ADD{other} \ADD{hyperparameters}.
\ifreview\par{\color{delcolor}\footnotesize\textsf{[Submission version:]} Our method also requires a key hyperparameter in $\sigma(t_{\text{min}})$. For best results, this should be decided via sweeping, although this is expensive computationally. A much cheaper but still solid alternative is to train a diffusion type classifier \cite{classifier_guidance} to distinguish the in-distribution and transported OOD set, and setting $\sigma(t_{\text{min}})$ to be the smallest amount of noise required to confuse the classifier.}\par\fi

There is also the extra compute cost of training the drifting model on top of the diffusion model, which takes $\sim8$ hours on 8×H200 or a $\sim7\%$ overhead for the XXL models\PROV{Rebuttal, reply to pftM: the proxy adds an inference sweep and one more fine-tuning}\ADD{, and, with the two-network sweep, the generation of samples at each threshold and one more fine-tuning run}.
\ifreview\par{\color{delcolor}\footnotesize\textsf{[Submission version:]} There is also the extra compute cost of training the drifting model on top of the diffusion model, which takes $\sim8$ hours on 8×H200 or a $\sim7\%$ overhead for the XXL models. }\par\fi

\PROV{Rebuttal, reply to oZkX, additional clarification on theory vs. practice (`an approximation (perhaps crude) of the optimal transport map')}\ADDBEGIN Our theory analyzes the regularized optimal transport map of Eq.~\eqref{eq:simple-reg-ot}, whereas in practice we learn the map with a drifting model, which we treat as a practical, and possibly crude, approximation of it.\ADDEND

\ifreview\begingroup\color{delcolor}\PROV{Removed by Adrian (superseded by the rebuttal's transport-map ablations)}Lastly, we've only tested one transport-map family (drifting models) so generality across CycleGAN/Schrödinger bridges/flow matching is conjectural for the moment.\endgroup\fi

\newpage
\section*{NeurIPS Paper Checklist}

\begin{enumerate}

\item {\bf Claims}
    \item[] Question: Do the main claims made in the abstract and introduction accurately reflect the paper's contributions and scope?
    \item[] Answer: \answerYes{} %
    \item[] Justification: Our claims accurately reflect the experiments and theoretical results obtained in the paper.

\item {\bf Limitations}
    \item[] Question: Does the paper discuss the limitations of the work performed by the authors?
    \item[] Answer: \answerYes{} %
    \item[] Justification: See limitations Appendix Section \ref{sec:limitations} in the main paper.

\item {\bf Theory assumptions and proofs}
    \item[] Question: For each theoretical result, does the paper provide the full set of assumptions and a complete (and correct) proof?
    \item[] Answer: \answerYes{} %
    \item[] Justification: Our theoretical results provide the full set of assumptions and complete proof in Section \ref{sec:theory} and Appendix Section \ref{app:simple}\PROV{Rebuttal, reply to pftM, `Bounding FID Instead of Wasserstein Distance': FID = W between fitted Gaussians <= W between embeddings (Gelbrich) <= L W (Lipschitz), written out as a lemma}\ADD{. The bound on FID and DINOv2 FD (Remark~\ref{rem:fid}) additionally assumes a Lipschitz feature map, as stated in Lemma~\ref{lem:fid}.}
\ifreview\par{\color{delcolor}\footnotesize\textsf{[Submission version:]}       Justification: Our theoretical results provide the full set of assumptions and complete proof in Section \ref{sec:theory} and Appendix Section \ref{app:simple}}\par\fi

    \item {\bf Experimental result reproducibility}
    \item[] Question: Does the paper fully disclose all the information needed to reproduce the main experimental results of the paper to the extent that it affects the main claims and/or conclusions of the paper (regardless of whether the code and data are provided or not)?
    \item[] Answer: \answerYes{} %
    \item[] Justification: We provide sufficient information about our method to program our algorithm in the Method section, the hyperparameters used in the main paper tables in the Experiments section, as well as the training configuration and computational requirements in the Appendix Section \ref{sec:appendix:training-details}. We also provide the implementation of the corruptions in the Appendix Section \ref{sec:appendix:corruptions}. Lastly, \ADD{our} code \ADD{is available at \url{https://github.com/adrianrm99/self-cleaning-release}}.
\ifreview\par{\color{delcolor}\footnotesize\textsf{[Submission version:]}       Justification: We provide sufficient information about our method to program our algorithm in the Method section, the hyperparameters used in the main paper tables in the Experiments section, as well as the training configuration and computational requirements in the Appendix Section \ref{sec:appendix:training-details}. We also provide the implementation of the corruptions in the Appendix Section \ref{sec:appendix:corruptions}. Lastly, we provide an anonymized version of the code.}\par\fi

\item {\bf Open access to data and code}
    \item[] Question: Does the paper provide open access to the data and code, with sufficient instructions to faithfully reproduce the main experimental results, as described in supplemental material?
    \item[] Answer: \answerYes{} %
    \item[] Justification: \ADD{Our} code \ADD{is} available \ADD{at} \ADD{\url{https://github.com/adrianrm99/self-cleaning-release}}. All data used is already publically available as for research use and was not created or publicized by us.
\ifreview\par{\color{delcolor}\footnotesize\textsf{[Submission version:]}       Justification: We provide an anonymous link to the anonymized code. We will make the code publicly available on github upon acceptance. All data used is already publically available as for research use and was not created or publicized by us.}\par\fi

\item {\bf Experimental setting/details}
    \item[] Question: Does the paper specify all the training and test details (e.g., data splits, hyperparameters, how they were chosen, type of optimizer) necessary to understand the results?
    \item[] Answer: \answerYes{} %
    \item[] Justification: We provide training and test details including data and hyperparameters in Appendix Section \ref{sec:appendix:training-details}.

\item {\bf Experiment statistical significance}
    \item[] Question: Does the paper report error bars suitably and correctly defined or other appropriate information about the statistical significance of the experiments?
    \item[] Answer: \ADD{\answerYes{}} %
\ifreview\par{\color{delcolor}\footnotesize\textsf{[Submission version:]}       Answer: \answerNo{} }\par\fi
    \item[] Justification: \ADD{Training} \ADD{several} \ADD{ImageNet-scale} diffusion models \ADD{per method} is not feasible\ADD{,} \ADD{so} \ADD{for} \ADD{the} \ADD{fog} \ADD{experiment} \ADD{we report} inference\ADD{-}redundancy standard deviations \ADD{of} FID and DINOv2 FD \ADD{(different generation seeds). For AFHQ, we report inference-redundancy standard deviations} for \ADD{all} \ADD{models and compare the two main models over 3 training seeds with Welch's $t$-test, which assumes normally distributed errors (Section \ref{sec:experiments_ood})}. \ADD{The captions and Appendix \ref{sec:appendix:error-bars} state what the error bars capture and how they are computed.}
\ifreview\par{\color{delcolor}\footnotesize\textsf{[Submission version:]}       Justification: Due to the intensive computational cost of training diffusion models, it is not feasible to train multiple runs. We provide inference redundancy standard deviations on our FID and DINOv2 FD results for Table \ref{tab:controlled-corruption-fog-performance-comparison}.}\par\fi

\item {\bf Experiments compute resources}
    \item[] Question: For each experiment, does the paper provide sufficient information on the computer resources (type of compute workers, memory, time of execution) needed to reproduce the experiments?
    \item[] Answer: \answerYes{} %
    \item[] Justification: See Appendix Section \ref{sec:appendix:training-details} Training Details.

\item {\bf Code of ethics}
    \item[] Question: Does the research conducted in the paper conform, in every respect, with the NeurIPS Code of Ethics \url{https://neurips.cc/public/EthicsGuidelines}?
    \item[] Answer: \answerYes{} %
    \item[] Justification: Our paper conforms to the NeurIPS code of ethics. All our experiments and results use publicly available data for which many models and extensive research has already been conducted.

\item {\bf Broader impacts}
    \item[] Question: Does the paper discuss both potential positive societal impacts and negative societal impacts of the work performed?
    \item[] Answer: \answerYes{} %
    \item[] Justification: See Social Impact in Appendix Section \ref{sec:social-impact}

\item {\bf Safeguards}
    \item[] Question: Does the paper describe safeguards that have been put in place for responsible release of data or models that have a high risk for misuse (e.g., pre-trained language models, image generators, or scraped datasets)?
    \item[] Answer: \answerNA{}{} %
    \item[] Justification: All our experiments and results use publicly available data for which many models and extensive research has already been conducted. Thus, no risks are introduced by our paper. See Appendix Section \ref{sec:social-impact} Societal Impact.

\item {\bf Licenses for existing assets}
    \item[] Question: Are the creators or original owners of assets (e.g., code, data, models), used in the paper, properly credited and are the license and terms of use explicitly mentioned and properly respected?
    \item[] Answer: \answerYes{} %
    \item[] Justification: All data and models used are publically available for research purposes, and their authors are appropriately credited.

\item {\bf New assets}
    \item[] Question: Are new assets introduced in the paper well documented and is the documentation provided alongside the assets?
    \item[] Answer: \answerNA{} %
    \item[] Justification: No new assets introduced.

\item {\bf Crowdsourcing and research with human subjects}
    \item[] Question: For crowdsourcing experiments and research with human subjects, does the paper include the full text of instructions given to participants and screenshots, if applicable, as well as details about compensation (if any)? 
    \item[] Answer: \answerNA{} %
    \item[] Justification: The paper does not involve crowdsourcing nor research with human subjects.

\item {\bf Institutional review board (IRB) approvals or equivalent for research with human subjects}
    \item[] Question: Does the paper describe potential risks incurred by study participants, whether such risks were disclosed to the subjects, and whether Institutional Review Board (IRB) approvals (or an equivalent approval/review based on the requirements of your country or institution) were obtained?
    \item[] Answer: \answerNA{} %
    \item[] Justification: The paper does not involve crowdsourcing nor research with human subjects.

\item {\bf Declaration of LLM usage}
    \item[] Question: Does the paper describe the usage of LLMs if it is an important, original, or non-standard component of the core methods in this research? Note that if the LLM is used only for writing, editing, or formatting purposes and does \emph{not} impact the core methodology, scientific rigor, or originality of the research, declaration is not required.
    \item[] Answer: \answerYes{} %
    \item[] Justification: See LLM usage declaration in Appendix Section \ref{sec:llm-usage}. 

\end{enumerate}

\end{document}